\documentclass[journal]{IEEEtran}

\usepackage{siunitx}
\usepackage{cite}  %
\usepackage[hidelinks]{hyperref}
\usepackage{multirow}
\usepackage{booktabs}
\usepackage{tabularx}
\usepackage[linesnumbered,ruled,vlined]{algorithm2e}
\usepackage{amsmath}
\usepackage{amssymb}
\usepackage[table]{xcolor}
\usepackage{graphicx}
\usepackage[normalem]{ulem}

\newcommand{\del}[1]{}
\newcommand{\addpar}{\par}

\newcommand{\rdel}[1]{}

\newcommand{\tdel}[1]{}

\newcommand{\udel}[1]{}
\newcommand{\sub}[1]{}
\newcommand{\exvnote}[1]{}
\newcommand{\exvpend}[1]{}
\newcommand{\exvold}[1]{}

\newcommand{\tablenote}[1]{\par\vspace{2pt}\noindent\parbox{\linewidth}{\scriptsize \setlength{\parindent}{0pt}#1}}  %

\SetKwInput{Input}{Input}
\SetKwInput{Output}{Output}

\SetCommentSty{mycommfont}

\renewcommand{\topfraction}{0.92}
\renewcommand{\dbltopfraction}{0.92}
\renewcommand{\textfraction}{0.06}
\renewcommand{\floatpagefraction}{0.85}
\renewcommand{\dblfloatpagefraction}{0.85}
\usepackage{iftex}
\ifXeTeX
  \usepackage{fontspec}
\fi

\graphicspath{{figures/}}

\begin{document}

\title{Optical Coherence Tomography Guided Hierarchical Global-to-Local Data-driven Tissue Deformation Framework for Robotic Palpation Planning}

\author{
        Guangshen Ma$^{*,\dagger}$,
        Tianhao Qin$^{*}$,
        Jiawei Liu,
        and~Mark Draelos
\thanks{$^{*}$ indicates equal contribution.}%
\thanks{$^{\dagger}$Corresponding author. Email: guangshe@umich.edu}%
\thanks{G. Ma, J. Liu and M. Draelos are with the Robotics Department, University of Michigan, Ann Arbor, MI 48109, USA.
T. Qin was with the Robotics Department, University of Michigan, Ann Arbor, MI 48109, USA, when this work was done, and is now with the Department of Robotics Engineering, Worcester Polytechnic Institute, Worcester, MA 01609, USA.
M. Draelos is also with the Department of Ophthalmology and Visual Sciences, Michigan Medicine, University of Michigan, Ann Arbor, MI 48109, USA.}%
\thanks{%
This work was partially supported by the National Institute of Biomedical Imaging and Bioengineering of the National Institutes of Health under award number DP2 EB039104.
The content is solely the responsibility of the authors and does not necessarily represent the official views of the National Institutes of Health.}%
}

\maketitle

\begin{abstract}
In medical robotics, a central challenge is to perceive, manipulate, and predict the shape of soft tissue at the microscale, where it deforms with changes in the tool pose and with tissue properties that are hard to identify.
Based on these challenges, we address the research question of whether a data-driven deformation model learned from optical coherence tomography (OCT) can predict the tissue surface with sufficient accuracy for intraoperative planning.
Focusing on the robot palpation task, we propose OCT-DeformNet, a hierarchical global-to-local (G2L) framework that searches for the palpation tool pose producing a target shape.
It solves the inverse problem with a global search followed by a gradient-based local refinement through its forward model, a multilayer perceptron that predicts the deformation of each surface point from the palpation vector and the pre-deformed surface.
On test data from five tissue samples, the forward model predicted the microscale surface deformation with mean errors of 0.10--0.14~mm on three silicone phantoms and 0.26--0.34~mm on two \textit{ex vivo} tissues.
In simulation with five tissue geometries, G2L planning lowered the shape error of local optimization from 0.57 to 0.51~mm, and from 0.47--0.56 to 0.40--0.42~mm for targets away from the initial palpation center.
With this hierarchical framework, OCT-DeformNet shows potential to support planning target shapes across tissues with different geometries without explicitly identifying their material and contact parameters, which could benefit autonomous medical interventions in biomedical engineering and medical robotics where tissue deforms with tool motion.

\end{abstract}

\begin{IEEEkeywords}
Optical coherence tomography, robotic palpation, soft tissue deformation, data-driven modeling, inverse planning, medical robotics, micro-scaled medical intervention.
\end{IEEEkeywords}

\begin{figure}[!t]
  \centering
  \includegraphics[width=\columnwidth]{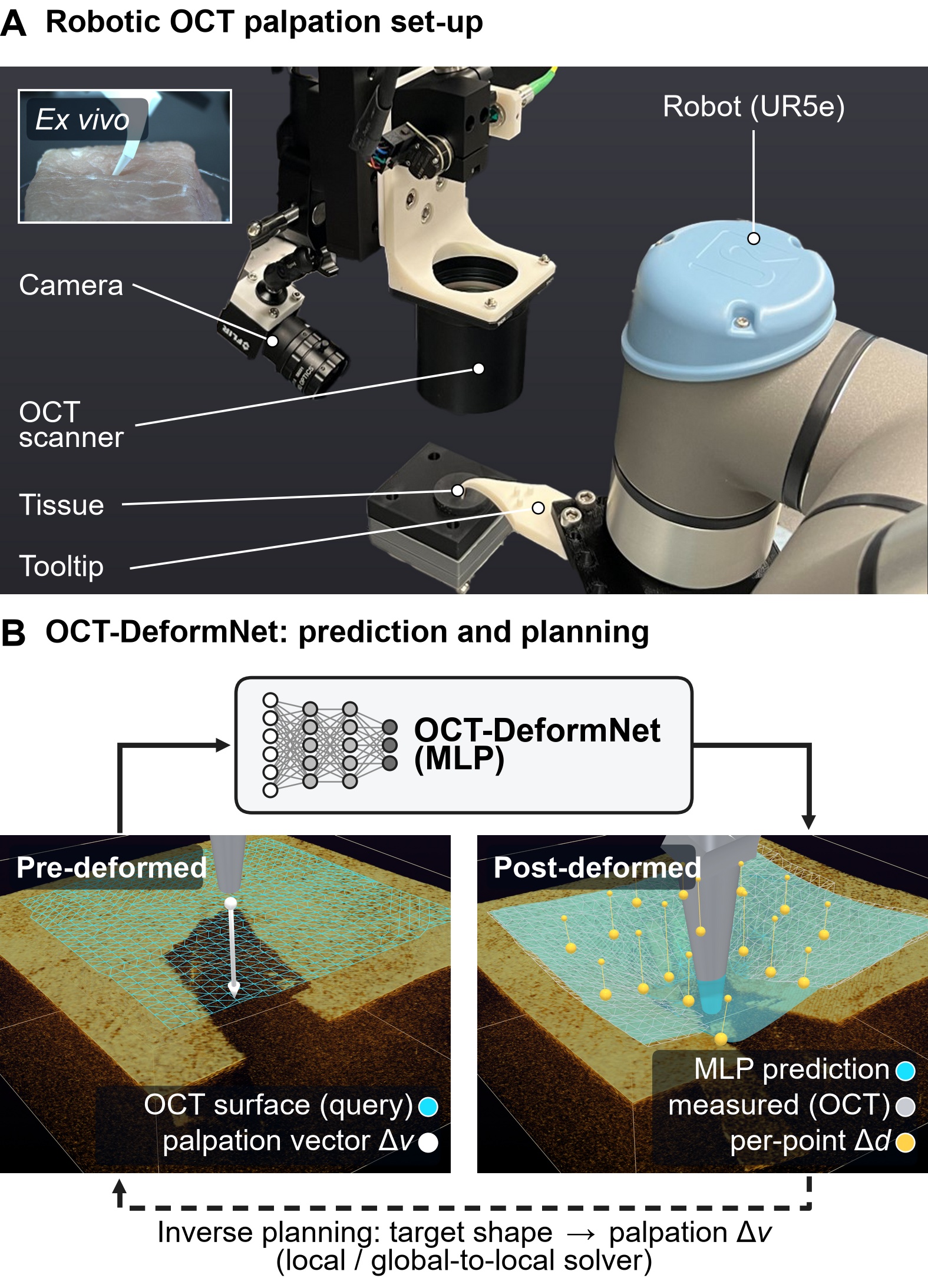}
  \caption{
  \textbf{Overview of OCT-DeformNet framework.} 
  (A)~Platform for robotic palpation with optical coherence tomography (OCT) feedback. The top-left view shows an example palpation of \textit{ex vivo} porcine tissue (camera photo). 
  (B)~Forward model and inverse planning, shown for a test palpation of the soft phantom.
  From the pre-deformed OCT surface (cyan wire, left) and the palpation vector $\Delta v$ (white arrow), the model predicts the displacement $\Delta d$ of every surface point (gold, a subset shown).
  Adding these displacements to the surface points gives the post-deformed surface (cyan shaded surface, right), which is compared with the post-deformed surface measured by OCT (light-gray wire).
  Gray: tooltip model at the commanded pose; 
  background: measured OCT volume before (left) and after (right) the palpation.
  For a target shape, the inverse planner uses the model to find the palpation configuration (local or global-to-local (G2L) solver).}
  \label{fig_official_1}
\end{figure}

\section{Introduction}
\IEEEPARstart{I}{n} robotic tissue intervention, the tool deforms the soft tissue as it touches, and the deformed shape determines where and how the next action is applied.
When the tool presses, lifts or holds tissue to expose a target, to prepare a suturing site or to guide a needle, the surgeon or the robot needs to anticipate the shape that a tool motion will produce \cite{pannek2024exploring, gupta1999surgical, liang2026vivo, yip2019robot}.
This motivates a model that predicts the deformed shape, which is expected to support intraoperative visualization and surgical planning serving as a real-time tissue-scale digital twin.  
When used inversely, this model should enable planning of the tool motion that produces a desired shape given by the surgeons. 
In retinal surgery, for example, where the tissue is thin and most tool--tissue forces lie below the threshold of human perception \cite{gupta1999surgical, pannek2024exploring}, the deformation needs to be predicted rather than sensed indirectly through the instrument.
This prediction is particularly important for both teleoperated and autonomous robotic surgery, where the accuracy of navigation and guidance depends on it.

However, predicting this deformation remains a challenging problem in medical robotics research. 
First, the tissue response is typically nonlinear, which can occur at a sub-millimeter scale and depends on the tool--tissue contact \cite{nguyen2020systematic, nowakowski2024learning}.
For example, a tool displacement of the same magnitude produces different shapes depending on the tool orientation, the tissue mechanics and the boundary conditions, which vary between patients and within one tissue \cite{wang2025dual, misra2008modeling, ahn2010measurement, zhang2017deformable}.
In addition, the contact region itself is hidden under the tool, which makes the deformation difficult to measure.

Existing perception solutions address this problem only in part.
Robotic palpation, which compensates for the missing direct contact in teleoperated surgery \cite{mir2024minimally}, has been used with force and tactile feedback to detect subsurface abnormalities \cite{bhattacharjee2024modeling}, to reconstruct and segment tumors \cite{uppuluri2024seebelow, lee2025image, hong2025intraoperative} and to plan palpation paths \cite{ju2022autonomous}.
These force and tactile signals, however, characterize only the tissue stiffness rather than the deformed shape.
In addition, surface sensors such as cameras and surgical microscopes observe the shape but lack the depth resolution needed at this scale~\cite{blostein1987error, stoyanov2010real}.
In contrast, optical coherence tomography (OCT) acquires depth-resolved volumes with micrometer resolution \cite{huang1991optical, drexler2008optical}.
Intraoperative OCT \cite{carrasco2017review, kim2023towards} has been integrated into surgical microscopes and has guided robotic needle insertion \cite{draelos2019optical}.
These applications show that OCT can measure the tissue surface before and after a tool action at the scale of the deformation.

Nonetheless, turning the OCT observations of tool--tissue interaction into a data-driven predictive model remains an open research question, both in how the observations are acquired and labeled and in which model is used.
The conventional approaches of physics-based models require material and contact parameters that are hard to identify for each tissue.
Data-driven models can address and resolve this identification by learning the deformation directly from observations, while most of them are trained on simulated or large datasets and are used to predict the deformation rather than to plan the tool action.
Thus, intraoperative use requires a generalizable model that learns from measurements of the specific tissue, predicts the deformation for new tool poses in real time and can be inverted for planning, which should show potential to support other tasks in medical robotics and biomedical engineering.

\subsection{Related Work}
\label{sec:related}
In this section, we review the related work on tissue variability, tool--tissue interaction, the reasons for using volumetric sensing, and how deformation has been modeled (physics-based simulation and data-driven models), which motivates our OCT-based data-driven approach.
\subsubsection{Tissue variability and tool--tissue interaction}
In medical interventions such as robotic surgery, models developed on data from one subset of a tissue type often perform poorly on data from another source within the same class (domain shift) \cite{muandet2013domain, xu2021learning}.
Existing solutions also struggle with dynamic environments and model inaccuracies in realistic surgical scenarios \cite{yip2023artificial}.
Moreover, tool--tissue interaction is a nonlinear and uncertain process where the tooltip position, orientation and tool geometry can also change the deformation \cite{neidhardt2023optical, chen2024surgem, mir2024minimally}. 
These complexities limit the real-time use and generalization of deformation models in intraoperative applications.

\subsubsection{3D volumetric sensing in small regions}
Given the complexity of tissue in medical interventions, observing its deformation at the microscale remains a key challenge for these delicate tissue manipulation tasks. 
Although sensory feedback informs deformation models and robot control in tissue manipulation and surgical tasks \cite{nichols2015methods}, most prior work used force and tactile feedback \cite{pinzon2016prevailing, ahn2010measurement}, where the tactile sensors observe fine local deformation, whereas force feedback conveys larger-scale resistance \cite{okamura2009haptic}.
Both, however, sense the contact at the tool rather than the shape of the surrounding tissue, which limits the accuracy of shape prediction for heterogeneous anatomy \cite{nguyen2020systematic, neidhardt2023optical}, and integrating them into surgical tools is difficult because they need to be miniature, sterilizable and robust \cite{konstantinova2014implementation}.
Non-contact surface sensors such as RGB-D cameras, stereo vision, structured light and laser scanning can be used to observe the shape directly, but they capture only the superficial layer and lack the resolution needed for microscale deformation in small scan regions \cite{taylor2016medical}.
In contrast, OCT uses low-coherence interferometry to acquire depth-resolved volumes with micrometer resolution \cite{huang1991optical, drexler2008optical}, and recent work on OCT-guided robotics has motivated algorithms for dynamic, deforming surgical scenes \cite{ma2025robotics}.
However, learning the deformation directly from the OCT feedback and using such a model to achieve shape prediction and plan the tool action remain an unsolved problem. 

\subsubsection{Physics-based simulation}
Predicting the deformation that OCT observes requires a tissue shape prediction model, and physics-based simulation is widely used for this in medical interventions \cite{nguyen2020systematic, misra2008modeling}.
For example, the finite element method (FEM) discretizes the tissue into elements and can produce accurate predictions, but it relies on assumed (often isotropic) material models and is computationally expensive for real-time use \cite{liu2025data, liang2024real, liu2021real}.
Particle-based methods such as position-based dynamics \cite{camara2016soft} model the tissue as interacting particles \cite{pan2015real, guo2025real, fang2023state}, but have difficulty with anisotropic and nonlinear material behavior, and their cost grows with the number of particles.
Our model adopts the idea of discretizing the surface into points, but learns the motion of each point from sensor data.
It therefore requires no explicit material model.

\subsubsection{Data-driven deformation models}
In soft tissue modeling, data-driven methods have been widely used to reduce the need for explicit material assumptions \cite{zhai2025fast, liu2025data, tonutti2017machine}, and deep learning enables fast predictions on complex real-world data \cite{kim2017data, huff2024deep}.
This fast inference makes data-driven models suitable for intraoperative tissue modeling, where the model is queried in real time during the procedure.
However, end-to-end networks that use raw 3D images such as OCT volumes need large amounts of raw sensor data and specialized processing of meshes or volumes, which makes training costly \cite{gessert2020deep}.
In addition, the data-driven tissue simulators based on graph networks predict particle and mesh dynamics but are trained on simulation data rather than on measurements \cite{sanchez2020learning, pfaff2021learning}.
In our work, we develop a model that is trained directly from OCT measurements of real tissue and queried point by point, which keeps it small and differentiable for planning.

\subsubsection{OCT data-driven soft tissue models}
Recent work formulates deformation modeling as a forward problem (predict the shape for a tool action) and an inverse problem (find the tool action for a desired shape) \cite{lampen2025learning, nowakowski2024learning, ou2023sim}, where the inverse problem infers causes from observed effects, as in patient-specific surgical planning \cite{bracamonte2022patient}.
In this work, we learn the forward model from OCT measurements of the tissue and solve the inverse problem through this model to plan the palpation for a target shape before it is executed on the robot.

\noindent
\textbf{Summary of the related works:}
These prior research works set the requirements for our proposed framework. 
The tissue variability problem motivates the development of a model learned from measurements of the specific tissue, and volumetric sensing identifies OCT as a sensor that observes the deformed surface at the scale of the tool.
Physics-based simulation contributes the discretization of the surface into points but relies on material models and is slow, whereas data-driven models are fast but have been trained on large raw data sets or on simulation.
To address these requirements, we develop a data-driven framework that learns the deformation directly from OCT observations of robotic palpation.
The proposed framework has four stages (Fig.~\ref{fig_official_1}): scan the tissue surface with OCT, palpate and label the deformation with an artifact-aware mask, learn the displacement of each surface point with a multilayer perceptron (MLP), and plan the palpation in the learned model with a global-to-local planner.

\subsection{Research Contributions}
To model the OCT-observed surface deformation of tissue at the microscale, we propose OCT-DeformNet, a data-driven model of the palpation-based deformation that takes neither tissue parameters nor the tool geometry as input.
We also present a hierarchical global-to-local inverse planner built on it and the robot--OCT system that collects the training data.
We summarize our main contributions as follows:
\begin{itemize}

    \item \textbf{System integration for OCT palpation data collection.}
    A calibrated robot--OCT platform that measures the tissue surface and the tool pose in one frame, with a protocol that covers a grid of tooltip orientations and depths on phantoms and \textit{ex vivo} tissue, and an artifact-aware mask that removes tool occlusion and complex-conjugate artifacts from the labels.

    \item \textbf{Data-driven forward prediction model.}
    A data-driven deformation model that learns the deformation from OCT observations and predicts the post-deformed surface from only the palpation vector and the pre-deformed surface, without a prior physical model, tissue material parameters or the tool geometry as input.
    A compact MLP predicts the displacement of each surface point with millisecond inference.
    It is validated on three silicone phantoms and two \textit{ex vivo} tissues and compared with a fitted physics-based model and other regressors (gradient-boosted trees, k-NN regression and a Gaussian process).
    
    \item \textbf{Hierarchical global-to-local inverse planner.}
    A global-to-local (G2L) planner that uses the learned model as a tissue-specific simulator to find the palpation configuration for a target shape.
    A global stage searches the configuration space to reduce the effect of poor initializations and local minima, and a gradient-based local stage refines the solution through the differentiable model.
    We evaluate it with the models of all five tissues for target shapes with known and unknown point correspondence and on measured OCT shapes with known palpation, and we test its sensitivity to initialization and planning settings.
    
    \end{itemize}

\section{Methods}\label{sec:methods}
The proposed framework separates OCT measurement, model learning and inverse planning and each stage can be verified on its own.
The calibrated platform was used to measure the tissue surface and the tool pose in one frame (Sections~\ref{sec:hw} and \ref{sec:calib}).
The palpation data were then labeled with an artifact-aware mask (Section~\ref{sec:data}).
From these labels, an MLP was trained to learn the displacement of each surface point (Section~\ref{sec:fwd}).
Finally, the learned model was applied to plan the palpation for a target shape (Sections~\ref{sec:inv} and \ref{ip_global_generalized_sec}).

\subsection{System Hardware}\label{sec:hw}

\begin{figure*}[t]
  \centering
  \includegraphics[width=\textwidth]{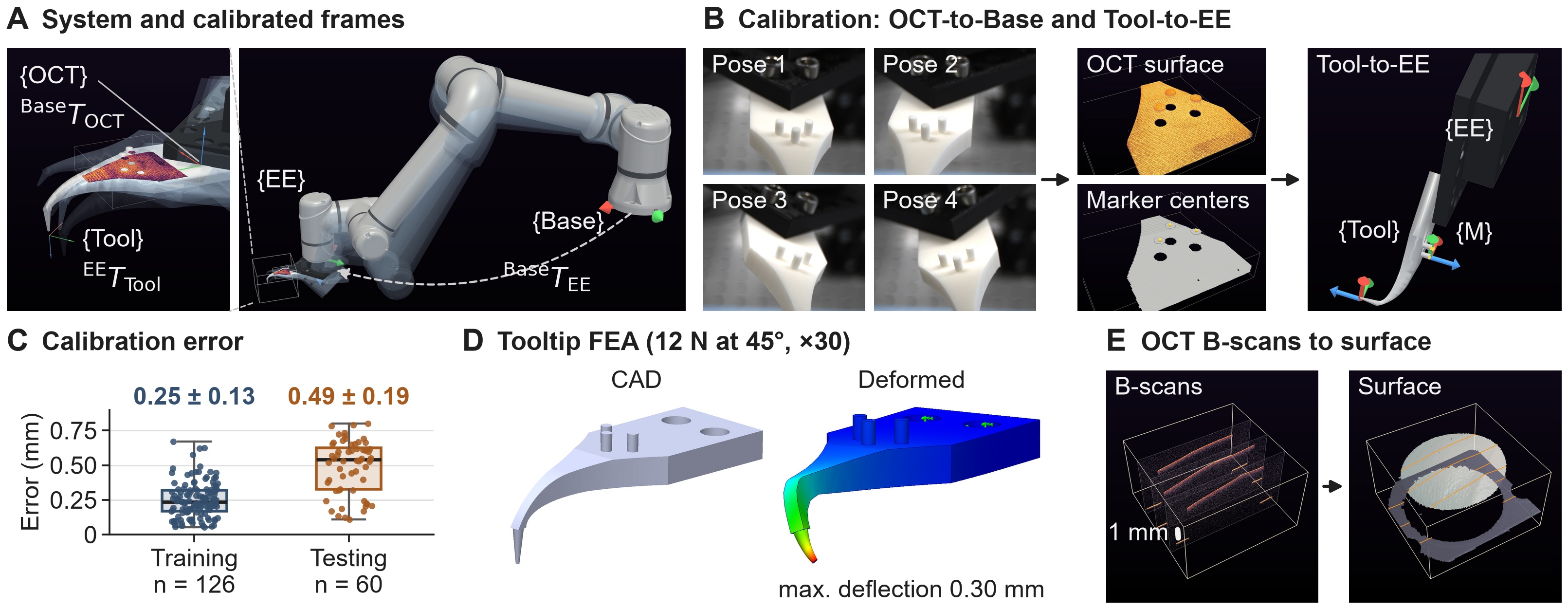}%
  \caption{\textbf{System and calibration.} 
  (A)~Robot (UR5e) and tooltip at a recorded calibration pose (opaque) with four further recorded calibration poses overlaid (translucent, measured joint angles), and the calibrated frames $\{\mathrm{Base}\}$, $\{\mathrm{EE}\}$, $\{\mathrm{Tool}\}$ and $\{\mathrm{OCT}\}$; left: enlarged view of the tooltip, the OCT field of view and the OCT surface of the tool markers (inferno color; kinematics scan setting, lateral pixel pitch 69.7~$\mu$m), mapped into $\{\mathrm{Base}\}$ with the calibration. 
  (B)~Calibration of the OCT-to-Base and Tool-to-EE transformations: the tool markers scanned with OCT in multiple robot poses (four camera images shown), the raw OCT volume of pose~1, the segmented OCT surface with the labeled marker centers (gold), and the tooltip CAD model in $\{\mathrm{EE}\}$ with the marker frame $\{\mathrm{M}\}$, the tooltip frame $\{\mathrm{Tool}\}$ and the OCT-measured marker centers of all 42 training poses mapped into $\{\mathrm{EE}\}$ (gold). 
  (C)~Calibration residuals for the training (in-sample; 42 poses, $n=126$ marker centers) and independent testing poses (20 poses, $n=60$); boxes: quartiles and median, whiskers: range, dots: individual markers. Mean $\pm$ SD (mm) above the boxes. 
  (D)~Finite element analysis of the tooltip under a worst-case $12\,\text{N}$ load at $45^\circ$ (displacement scaled $30\times$, maximum deflection 0.30~mm). 
  (E)~Three raw B-scans of one OCT volume (soft phantom, tool-free scan; palpation scan setting, pixel pitch 106.7~$\mu$m lateral, 13.4~$\mu$m axial) shown as translucent slices at their positions in the scanned volume (noise floor transparent, axial direction stretched $3\times$ for display, scale bar 1~mm axial), and the surface reconstructed from all B-scans (height-shaded); orange lines: segmented profiles of the three B-scans.
  }
  \label{fig_official_2}
\end{figure*}

The OCT data collection platform (Fig.~\ref{fig_official_2}A) consists of a UR5e robot arm (Universal Robots) with a palpation tool on the end-effector, a tissue sample (phantom or \textit{ex vivo} tissue), a tabletop OCT scanner and a color camera.

\subsubsection{OCT engine}
We built a custom \qty{1064}{\nano\meter} swept-source OCT engine with a Mach-Zehnder fiber interferometer, a balanced photoreceiver (Thorlabs), a 1~GS/s digitizer with dual-edge sampling (ATS-9364, AlazarTech) and a \qty{400}{\kilo\hertz} source (Thorlabs).
The scanner covers about $37\times37$~mm$^2$ with a depth of about 10~mm, and a volume takes about 1.0~s.
Two scan settings were used.
The palpation and calibration volumes have $350\times350$ A-scans with a lateral pixel pitch of 106.7~$\mu$m.
For surface reconstruction, they are resized along the axial direction to a pitch of 28.9~$\mu$m.
The kinematics volumes have $512\times512$ A-scans with lateral and axial pitches of 69.7 and 13.4~$\mu$m.
To reconstruct the surface, each B-scan is smoothed with an edge-preserving bilateral filter, the surface is segmented as the column-wise maximum intensity, and the segmented B-scans are stitched into a surface (Fig.~\ref{fig_official_2}E).

\subsubsection{Palpation tool}
The tool has a curved geometry that reduces occlusion of the OCT field of view and keeps the tip rigid under large palpation forces.
The tip is 10~mm long and 1.0~mm thick.
It was 3D printed in glass-reinforced resin (Rigid 10K, Formlabs) and carries three fiducial markers for calibration (Fig.~\ref{fig_official_2}B).
To verify the rigidity of the tip, we performed a finite element analysis (FFEPlus iterative solver) under 12~N at $45^\circ$, which gave a maximum deflection of 0.30~mm (Fig.~\ref{fig_official_2}D).
The tool covers tilt angles of $[-24, 0]^\circ$ and sweep angles of $[-30, +30]^\circ$ in the robot base frame.

\subsection{System Calibration and Kinematics}
\label{sec:calib}
To describe the OCT surfaces and the tool pose in one frame, we estimate the OCT-to-Base and Tool-to-EE transformations and use the robot base as the global frame.
Adapting conventional hand--eye calibration \cite{tsai1989new}, we use three markers on the tool as a calibration pattern $\{\text{M}\}$ and move the tool with the robot through poses that cover translations and orientations.
For robot pose $i$ and marker $j$ ($j=1,2,3$), the residual is
\begin{equation}
\label{eq:f_calib_presub}
r_{ij} = [I_3 \; 0] \left( {}^{\text{Base}}T_{\text{OCT}} \, {}^{\text{OCT}}\tilde{p}_{ij} - {}^{\text{Base}}T_{\text{EE}}(q_i) \, {}^{\text{EE}}T_{\text{M}} \, {}^{\text{M}}\tilde{p}_{j} \right)
\end{equation}
where ${}^{\text{OCT}}\tilde{p}_{ij}$ is the marker center extracted from the OCT surface, ${}^{\text{M}}\tilde{p}_{j}$ the marker position in $\{\text{M}\}$ (homogeneous coordinates) and ${}^{\text{Base}}T_{\text{EE}}(q_i)$ the pose of $\{\text{EE}\}$ in $\{\text{Base}\}$ given by the forward kinematics of joint configuration $q_i$.
OCT voxel indices are converted to millimeters with the pixel pitches, ${}^{\text{OCT}}\tilde{p} = \mathrm{diag}(s_x, s_y, s_z, 1)\,\tilde{p}_{\text{Img}}$.
With $N_q$ poses, the optimization problem of the calibration is
\begin{equation}
\label{calib_main_eq}
\min_{{}^{\text{Base}}T_{\text{OCT}}, \, {}^{\text{EE}}T_{\text{M}}} \sum_{i=1}^{N_q} \sum_{j=1}^{3} \left\| r_{ij} \right\|_2^2,
\end{equation}
solved for the 12 parameters (two Euler-angle triplets and two translations) with the Levenberg--Marquardt algorithm (MATLAB).
To obtain the tooltip frame from ${}^{\text{EE}}T_{\text{M}}$, the marker centers labeled in the tool CAD model are registered to the marker frame $\{\text{M}\}$ by a least-squares rigid registration (Kabsch algorithm), which gives ${}^{\text{M}}T_{\text{CAD}}$.
With the tooltip labeled in the CAD model, the tool transformation follows as ${}^{\text{EE}}T_{\text{Tool}} = {}^{\text{EE}}T_{\text{M}}\,{}^{\text{M}}T_{\text{CAD}}\,{}^{\text{CAD}}T_{\text{Tool}}$.
The robot kinematics and the OCT surfaces are thus expressed in one frame.

For data collection, a palpation center and orientation define the target tooltip pose ${}^{\text{Base}}T_{\text{Tool}}$, and the joint configuration is obtained from
\begin{equation}
\label{eq:ik_optimization}
q_{\text{IK}} = \arg\min_{q} \left\| {}^{\text{Base}}T_{\text{EE}}(q) \, {}^{\text{EE}}T_{\text{Tool}} - {}^{\text{Base}}T_{\text{Tool}} \right\|_F
\end{equation}
with a standard numerical inverse-kinematics solver. A palpation trajectory is a sequence of such solutions.

\begin{figure*}[t]
  \centering
  \includegraphics[width=0.98\textwidth]{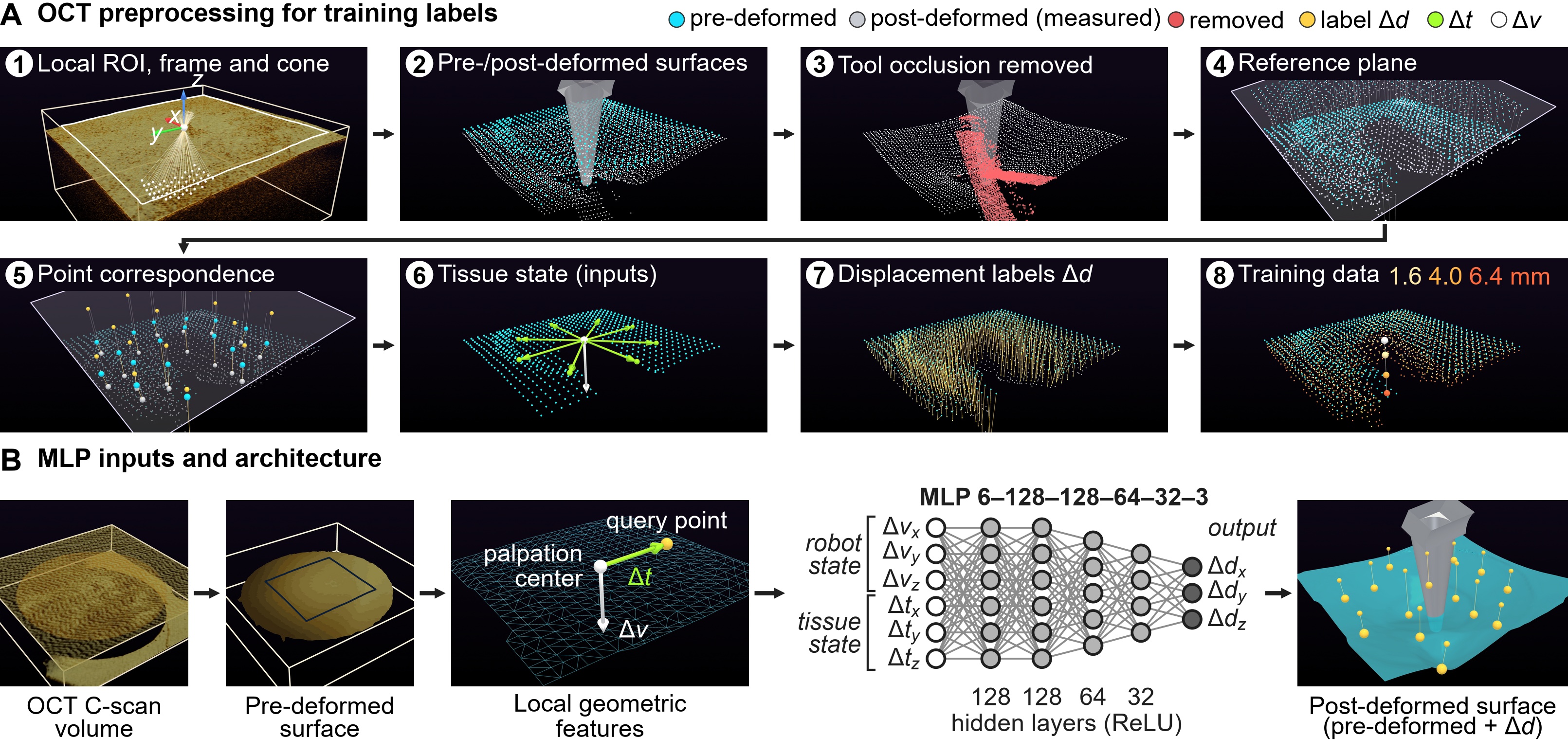}%
  \caption{
  \textbf{Data preprocessing and forward model prediction workflow}, shown for one palpation frame of the soft phantom (the case of Fig.~\ref{fig_official_1}: test orientation with tilt $-15^\circ$ and sweep $-12^\circ$, 6.4-mm penetration). 
  Training orientations are processed identically. 
  (A)~Label generation: (1)~a local frame with the axes of the robot base frame is placed at the palpation center with a fixed region of interest (ROI). The lines are the commanded tooltip paths of all recorded orientations (palpation cone). 
  (2)~Pre-deformed surface and raw post-deformed OCT points with the tool at its commanded pose. 
  (3)~The artifact-aware mask removes the occluded and artifact points (red, 16\% of the ROI points in this frame). 
  (4)~Both surfaces are projected onto a reference plane normal to the tool axis, and 
  (5)~each pre-deformed point is paired with the nearest projected post-deformed point. 
  (6)~The tissue state of a point is its center-to-point vector $\Delta t$, and the robot state is the palpation vector $\Delta v$. 
  (7)~The displacement labels $\Delta d$ connect the paired points. 
  (8)~Each orientation contributes nine depths (labeled surfaces shown at 1.6, 4.0 and 6.4~mm penetration). 
  (B)~MLP inputs and architecture: from the OCT C-scan volume, the pre-deformed surface is segmented (ROI marked). 
  Each query point is described by $\Delta v$ (robot state) and its center-to-query vector $\Delta t$ (tissue state). 
  The network (6--128--128--64--32--3, ReLU) predicts the displacement $\Delta d$ of the point, and the post-deformed surface is the pre-deformed surface displaced by $\Delta d$ at every point (MLP prediction shown).
  }
  \label{fig_official_3}
\end{figure*}

\subsection{OCT Data Collection and Labels}
\label{sec:data}
\subsubsection{Data collection protocol}
With the calibrated palpation tool and the OCT in one frame, the robot palpates the tissue over a grid of tool orientations and depths while the OCT records the deformation.
The pre-deformed surface is scanned first (pre-scan), and the palpation center, the contact point of the tool on the pre-deformed surface, is selected on it (the centers of each tissue are given in Section~\ref{sec:setup}).
A local frame at the palpation center (Fig.~\ref{fig_official_3}A) has the axes of the robot base frame, so the model does not depend on the robot coordinate system, and a fixed region of interest (ROI) around the center captures the deformation.
The tooltip is moved in a stop-and-scan pattern (to ensure robust OCT data collection) with tilting angles from $-24^\circ$ to $0^\circ$ ($6^\circ$ steps) and sweeping angles from $-30^\circ$ to $+30^\circ$ ($12^\circ$ steps, about the $x$ axis of the local frame, applied after the tilt about $y$).
For each orientation, the tool is commanded along the palpation direction from 0.0 to 8.0~mm (limited by the imaging depth) in 0.8-mm steps, starting 1.6~mm before contact.
The data therefore cover tissue penetrations (commanded travel beyond contact) of 0--6.4~mm.

\subsubsection{Occlusion and artifacts}
\label{sec:label_occlusion}
For the robotic OCT system, the opaque tool affects the scan in two ways.
The tip, pushed into the tissue, hides the region around the contact.
The shaft lies 5--10~mm above the OCT depth window.
It is not imaged itself, but it shadows the tissue beneath it.
Its complex-conjugate (mirror) image, a known artifact of Fourier-domain OCT~\cite{wojtkowski2002full, drexler2008optical}, and its shadow appear as patches near the top or the bottom of the depth window, partly outside the vertical projection of the tool.
Thus, we developed an artifact-aware mask that removes both effects from the labels.
The mask places the tool CAD model at the commanded pose with the robot kinematics and the calibration of Section~\ref{sec:calib}, and it is applied to the full-resolution post-deformed point cloud before downsampling. 

\begin{figure*}[t]
\centering
\includegraphics[width=0.98\textwidth]{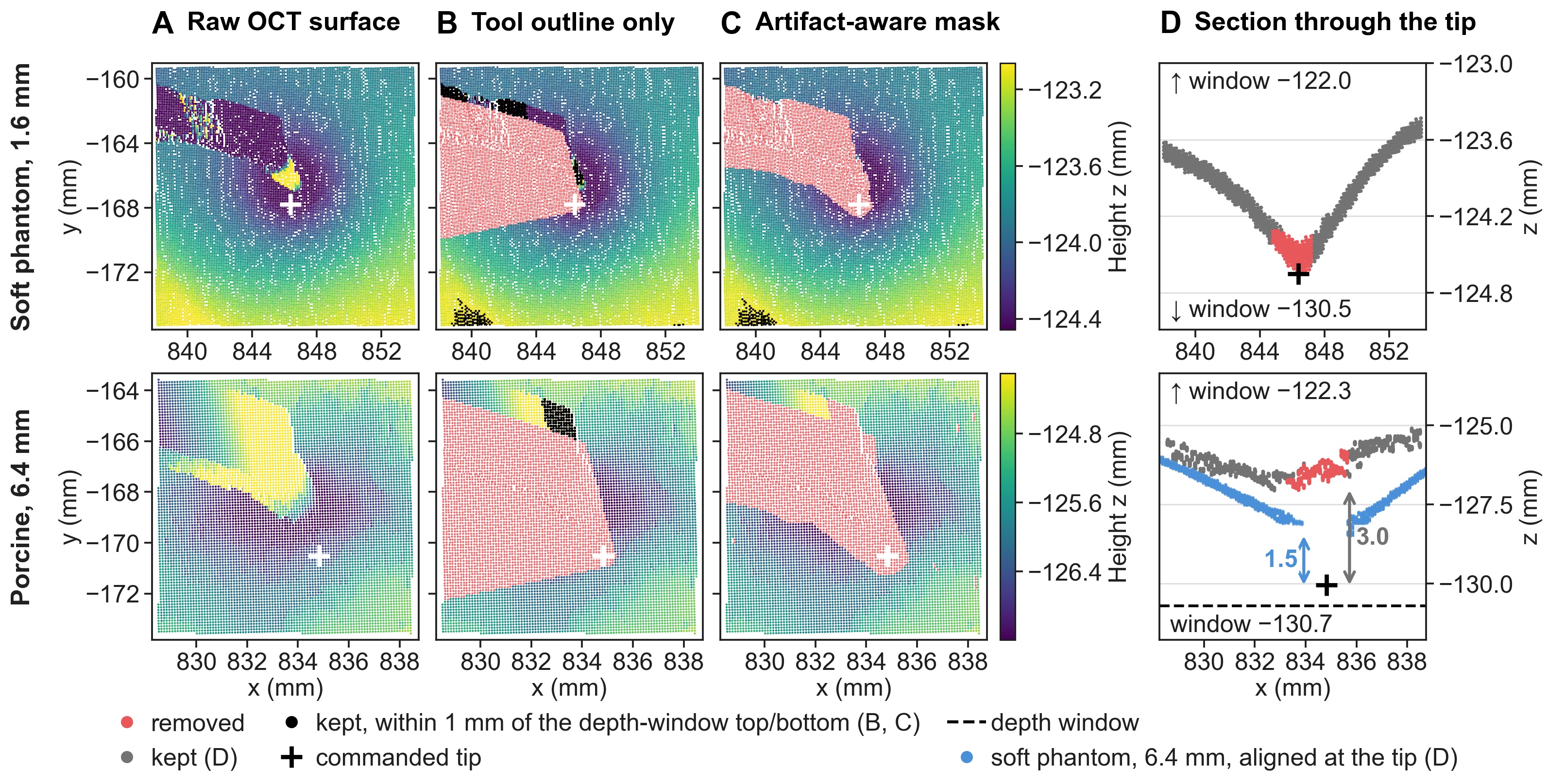}
\caption{\textbf{Tooltip artifact-aware occlusion mask.}
Top: soft phantom, 1.6~mm penetration; bottom: porcine tissue, 6.4~mm. 
(A)~Raw OCT surface in the ROI (color: height). The shaft, above the depth window, appears as shadow and complex-conjugate patches. 
(B)~Projected tool outline only (removed points in red); black: kept points within 1~mm of the top or the bottom of the depth window (shaft artifacts next to the tool). The black patch far from the tool in the top row is the phantom edge. 
(C)~Artifact-aware mask (Section~\ref{sec:label_occlusion}). 
(D)~Section through the tip ($\pm0.3$~mm in $y$, vertical axis expanded): removed (red) and kept (gray) points, the commanded tip position (+), which lies below the visible surface because the tip is pushed into the tissue, and the OCT depth window (dashed, or arrows when outside the plotted range). Bottom row, blue: kept points of the soft phantom at the same 6.4~mm penetration, shifted so that its commanded tip coincides with the porcine tip; arrows: distance from the tip to the lowest visible surface (1.5~mm for the phantom, 3.0~mm for porcine tissue). +: commanded tip in all panels.}
\label{fig:appendix_v3_mask}
\end{figure*}

Specifically, the tooltip mask removes four sets of points: 
(i)~the tool footprint, i.e., the tool mesh at the commanded pose (rasterized on a 0.05-mm grid) projected onto the base $xy$ plane and dilated by 0.3~mm, which covers the region around the tip; 
(ii)~implausible points, which rise more than 1~mm above the pre-deformed surface (0.5~mm within 3~mm of the tool) or sink more than the commanded penetration plus 1~mm; 
(iii)~the mirror image of the shaft, i.e., points within 1~mm of the top of the depth window and within 3~mm of the tool; 
and (iv)~points outside the largest 3D connected component (link distance 0.25~mm), which is kept as the tissue surface (Fig.~\ref{fig:appendix_v3_mask}).
We then apply statistical outlier removal \cite{yap2013quantitative} and keep a pre-deformed point only where its nearest post-deformed point in $xy$ is kept.
The mask removed 16\% (soft and middle phantoms), 26\% (hard phantom), 27--31\% (chicken) and 27\% (porcine) of the ROI points, and it reduced the share of labels that the commanded penetration cannot explain from 0.3--0.4\% to at most 0.01\% (phantoms) and from 0.8--2.9\% to at most 0.02\% (\textit{ex vivo}, with the per-trajectory reference of Section~\ref{sec:exv_reference}).
Training labels therefore contain only observed displacements, and occluded regions contribute no inputs.

\subsubsection{Displacement labels}
Building the displacement labels from the masked surfaces requires a corresponding post-deformed point for each pre-deformed point, but a pre-deformed point can correspond to several points of the post-deformed surface.
We thus project both surfaces onto a reference plane perpendicular to the palpation direction (Fig.~\ref{fig_official_3}A, steps 4--5), build point correspondences with a $k$-nearest-neighbor search, and use the displacement of each pre-deformed point as its label (step~7).
Each labeled point gives one training sample of the forward model (Section~\ref{sec:fwd}).
The inputs are the palpation vector of the frame and the vector from the palpation center to the point, and the target is the three-component displacement.
One palpation frame provides a dense set of point-wise samples.

\subsection{Forward Prediction Model}
\label{sec:fwd}
From these displacement labels, the forward model learns the deformation of each surface point.
The pre-deformed OCT surface is considered as a set of points, and the model predicts the displacement of each point for a given tooltip movement.
The displaced points form the post-deformed surface.
For a surface point $p_k$, the MLP predicts
\begin{equation}
\label{eq:forward_mlp}
\Delta d = f_{\text{MLP}}( \Delta X_{\text{robot}}, X_{\text{tissue}} ), \quad X_{\text{tissue}} = p_{k} - p_{\text{center}},
\end{equation}
where $\Delta X_{\text{robot}} \in \mathbb{R}^3$ is the palpation vector from the palpation center to the commanded tooltip position, which encodes both the displacement and the orientation of the tooltip, $X_{\text{tissue}} \in \mathbb{R}^3$ is the center-to-point vector (the tissue state), and $p_{\text{center}}$ is the palpation center.
In the figures and in Algorithm~\ref{generalized_algorithm_1}, the palpation vector is written $\Delta v$, the tissue state $\Delta t$ and the palpation center $c$.
The post-deformed position is
\begin{equation}
\label{eq:point_update}
p_{k}' = p_{k} + \Delta d .
\end{equation}
Although existing methods such as graph and point-cloud networks can encode the surface geometry around a point \cite{li2024graph, qi2017pointnet}, encoding spatial relations remains challenging, and relating a query point to all other points is computationally expensive \cite{shi2020point}.
In contrast, the center-to-point vector $X_{\text{tissue}}$ in Eq.~\eqref{eq:forward_mlp} describes each point by its position relative to the palpation center, a compact alternative that reduces the computational cost of inference.
The network thus maps two three-component inputs, the palpation vector and the center-to-point vector, to the three-component displacement of the point.
The inputs are used in millimeters without normalization.
The MLP has four hidden layers with 128, 128, 64 and 32 neurons and ReLU activations (Fig.~\ref{fig_official_3}B).
The loss function is the mean Euclidean distance between predicted and labeled displacements over a mini-batch of $B$ samples,
\begin{equation}
\label{eq:mse_loss}
\mathcal{L} = \frac{1}{B} \sum_{i=1}^{B} \left\| \hat{y}_{i} - y_{i} \right\|_2 ,
\end{equation}
and the network is trained with Adam (learning rate $10^{-3}$, weight decay $10^{-4}$, batch size 256) for 60 epochs in PyTorch on an NVIDIA RTX A2000 (12~GB) GPU. The model of the last epoch is used.
The deployed models use a random 70\%/30\% training/validation split of the samples (samples of the same palpation configuration can fall in both sets), and the random seeds are fixed for reproducibility.
The validation split is used only to monitor training.

All forward results and the measured inverse targets (Exp-3D) are computed on separately collected test data with tool poses different from the training ones (orientations on the phantoms, locations on \textit{ex vivo} tissue).
The controlled studies (Gaussian targets and ablation, Tables~\ref{fp_shape_generalization_test} and \ref{fp_ablation_phase_I} in the appendix) instead use a split grouped by palpation configuration, standardized inputs and the best-validation checkpoint, so that no test configuration is seen in training.
The deployed models were kept because these choices changed the errors by at most 0.01~mm (Section~\ref{sec:fp_results}).
In summary, the model needs only the palpation vector and the pre-deformed surface as input, and no tissue material parameters or tool geometry.

\subsection{Inverse Problem: Palpation Planning for a Target Shape}
\label{sec:inv}
As the learned model is differentiable, an optimization over the palpation configuration can then be used to find the palpation that produces a desired surface shape.
Given a target surface, for example a shape required for suturing or tissue manipulation, the planner seeks the palpation configuration whose predicted surface is closest to the target.
For a target point $p^*$ and a query point $X_{\text{query}}$ of the pre-deformed surface, the palpation center is the initial center $X_{\text{tissue}}^{\text{org}}$ shifted by $\Delta X_{\text{tissue}}$, and the query point has the tissue state $X_{\text{tissue}} = X_{\text{query}} - ( X_{\text{tissue}}^{\text{org}} + \Delta X_{\text{tissue}} )$ (the center-to-point vector of Eq.~\eqref{eq:forward_mlp}).
The single-point problem over the palpation vector $\Delta X_{\text{robot}} = [\Delta x, \Delta y, \Delta z]^T$ and the change of the palpation center $\Delta X_{\text{tissue}}$ is
\begin{equation}
\label{eq:inverse_optimization_single}
\begin{aligned}
\min_{\substack{\Delta X_{\text{robot}}\\ \Delta X_{\text{tissue}}}} \; & \left\| g( \Delta X_{\text{robot}}, \Delta X_{\text{tissue}}; X_{\text{query}} ) - p^* \right\|_2^2 \\
\text{s.t.} \; & \Delta x^2 + \Delta y^2 + \Delta z^2 \leq \Delta r^2, \;\; \Delta z \leq 0, \\
& \Delta x^2 + \Delta y^2 \leq \Delta z^2 \tan^2\theta_{\text{max}}, \\
& X^{\min} \leq \Delta X_{\text{robot}}, \, \Delta X_{\text{tissue}} \leq X^{\max},
\end{aligned}
\end{equation}
where $g(\cdot)$ incorporates the trained forward model, which returns the predicted post-deformed position of the query point, $X_{\text{query}} + f_{\text{MLP}}(\Delta X_{\text{robot}}, X_{\text{tissue}})$ (Eqs.~\eqref{eq:forward_mlp}--\eqref{eq:point_update}).
The constraints restrict the palpation vector to a downward cone with maximum length $\Delta r = 8$~mm and half-angle $\theta_{\text{max}} = 25^\circ$ about the contact point, and both variables to a $\pm10$~mm box per axis.
The problem is solved with a constrained trust-region method (SciPy trust-constr) using the analytical gradient
\begin{equation}
\label{eq:gradient_derivation}
\frac{\partial G}{\partial X} = 2 \left( g(X) - p^* \right)^T \frac{\partial g}{\partial X}, \quad G = \| g(X) - p^* \|_2^2,
\end{equation}
where $X = [\Delta X_{\text{robot}}^T, \Delta X_{\text{tissue}}^T]^T$ and the network Jacobian $\partial g / \partial X$ is obtained by automatic differentiation of the frozen MLP.
\begin{figure*}[t]
  \centering
  \includegraphics[width=\textwidth]{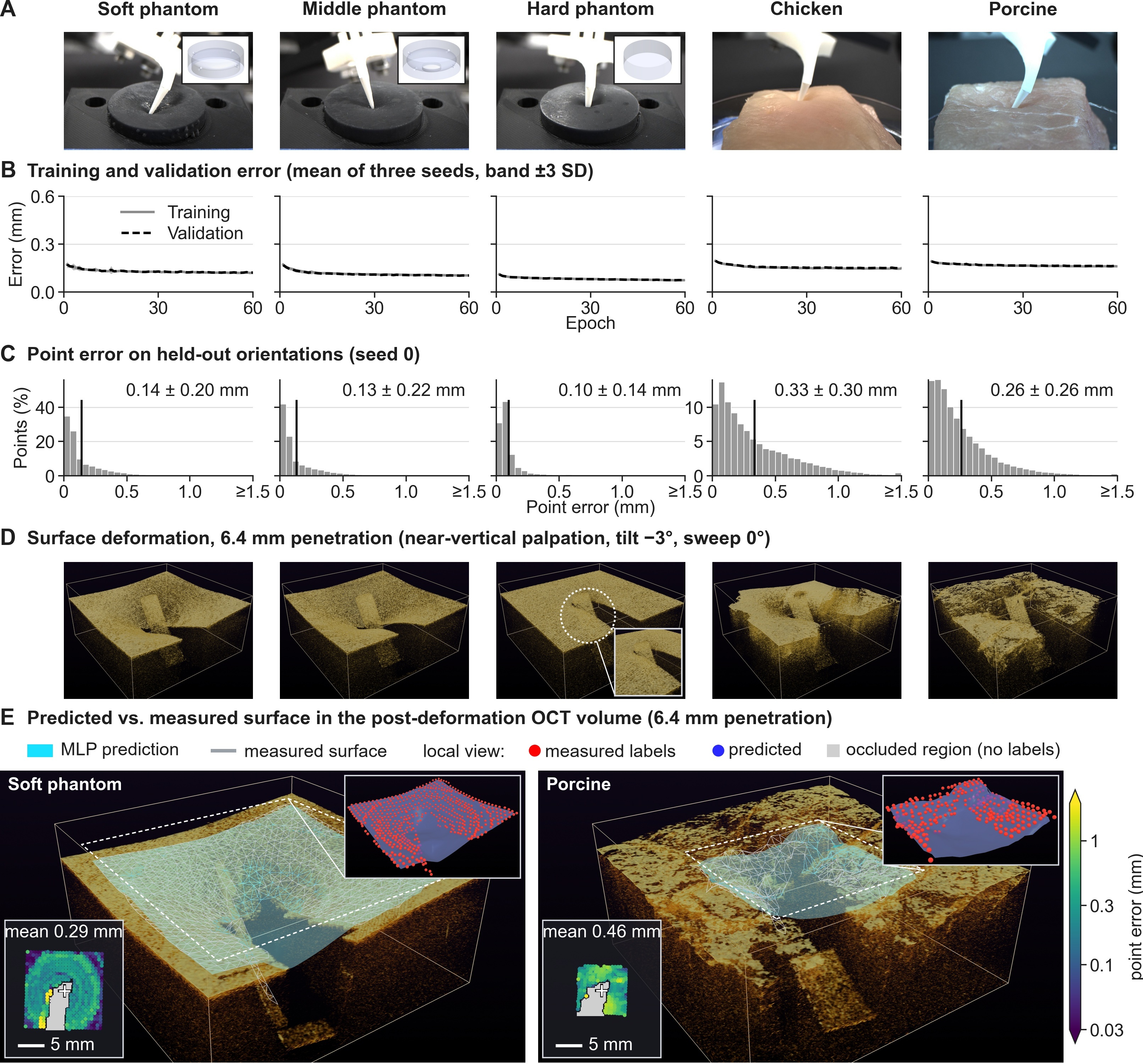}
  \caption{\textbf{Forward prediction on phantoms and \textit{ex vivo} tissue.}
     (A)~Specimens: soft, middle and hard silicone phantoms (view: phantom designs), \textit{ex vivo} chicken and porcine tissue. 
     (B)~Training and validation error over 60 epochs. The training loss is the mean Euclidean distance between predicted and labeled displacements, i.e., the mean point error (validation: 30\% of the training points selected at random, i.e., in distribution, because they share palpation configurations with the training points; mean over three seeds, band $\pm3$~SD). 
     Generalization is shown in (C). 
     (C)~Histogram of the point error on the test data (tool orientations or locations different from training, seed 0, errors $\ge 1.5$~mm in the last bin; vertical line and label: mean $\pm$ SD). 
     (D)~Measured post-deformation OCT volumes of the five specimens for one near-vertical test palpation (tilt $-3^\circ$, sweep $0^\circ$, 8~mm commanded travel, 6.4~mm penetration), 
     same $18\times18\times8.5$~mm crop. 
     Palpation scans, lateral pixel pitch 106.7~$\mu$m, axial 13.4~$\mu$m; local view: magnified contact region of the hard phantom. 
     (E)~Soft phantom and porcine tissue, one test frame (tilt $-15^\circ$, sweep $-12^\circ$, 6.4~mm penetration): measured post-deformation OCT volume (inferno; same $18\times18\times8.5$~mm crop, pixel pitch, camera and scale for both tissues; A-scans of the occluded region muted), measured post-deformed surface (gray wire) and MLP-predicted surface (cyan) in the same OCT frame; 
     dashed: labeled region ($16\times16$~mm soft phantom, $10\times10$~mm porcine).
     Top right: local view of the same frame with the measured labeled points (red) and the predicted surface (blue).
     Bottom-left: point error of every labeled point (predicted vs.\ labeled position; top view, same scale for both tissues, scale bar 5~mm; gray: occluded region without labels; $+$: palpation center; log color scale). 
     The mean is that of this frame at maximum penetration, compared with 0.14~mm (soft phantom) and 0.26~mm (porcine) over all test frames.
    }
  \label{fig_official_4}
\end{figure*}

For a surface, the cost is summed over an $N \times N$ grid of reference points ($N$ is given with each experiment, e.g., $N=3$ for the G2L comparison of Exp-3C and $N=10$ for the far targets) on a plane through the query point centroid: 
\begin{equation}
\label{eq:inverse_optimization_multi}
\min_{\Delta X_{\text{robot}}, \, \Delta X_{\text{tissue}}} \sum_{i=1}^{N^2} \left\| p_i + f_{\text{MLP}} \left( \Delta X_{\text{robot}}, X_{\text{tissue}, i} \right) - p_{i}^* \right\|_2^2 ,
\end{equation}
where $p_i$ is the $i$-th reference point, $X_{\text{tissue}, i}$ its tissue state and $p_i^*$ its target point.
This cost requires a correspondence between the reference points and the target points.
When the target is a predicted or measured surface of the same pre-deformed points, the correspondence between the predicted and the target points is known (each reference point is paired with its own target point).

For an arbitrary target shape, the correspondence is unknown, so the point pairs are taken from a nearest-neighbor search between the target and the current prediction, which can be updated at each outer iteration of the solver.
When the palpation center is optimized as well, it is initialized at the center of the reference grid.
In summary, the local solver is a gradient-based refinement through the learned model from a single initialization, so with unknown correspondence its result depends on that initialization (Section~\ref{ip_global_generalized_sec}).

\begin{algorithm}[t]
\caption{Global-to-Local Palpation Planning}
\label{generalized_algorithm_1}
\small
\SetKwProg{Fn}{procedure}{}{}
\SetKwFunction{LocalSolve}{LocalSolve}
\Input{target surface $P^*$; trained MLP $f$; pre-deformed surface $Q$; correspondence mode (known / unknown); global strategy $S$}
\Output{palpation configuration $\xi^* = (c^*, \Delta v^*)$: center $c^*$ on the surface, palpation vector $\Delta v^* \in \mathbb{R}^3$}
\tcp{\normalfont\bfseries\color{black}1. Parameters}
grid: $N\times N$ reference points on the plane through the centroid of $Q$ (Eq.~\eqref{eq:inverse_optimization_multi})\;
$\mathcal{K}$: $\|\Delta v\|_2 \le \Delta r = 8$~mm, $\Delta z \le 0$, cone $\theta_{\max} = 25^\circ$, $\pm10$~mm box (Eq.~\eqref{eq:inverse_optimization_single})\;
local: $K_{\text{out}}\times K_{\text{in}} = 30\times3$ steps from $\Delta v_0 = (6, 10, -15)$~mm $\notin \mathcal{K}$ (Exp-3A: $(0,0,-12)$~mm, Exp-3B: target $+\,(2,-2,-6)$~mm)\;
global ($S$): BNB levels 0--3 ($\le 85$ centers), BOA 10 (5 random), Grid $3\times3$, Random 10\;
\BlankLine
\tcp{\normalfont\bfseries\color{black}2. Local solver (inner loop), center fixed}
\Fn{\LocalSolve{$c$, $\Delta v_0$}}{
  \tcp{$c$: candidate center from the global solver; $\Delta v_0$: initial palpation vector}
  $\Delta v \gets \Delta v_0$\;
  \For{$k = 1, \dots, K_{\text{out}}$}{
    \lIf{unknown correspondence}{pair each target point with its nearest point of $f(c, \Delta v)$ (of the pre-deformed surface at $k=1$)}
    $K_{\text{in}}$ trust-region steps on Eq.~\eqref{eq:inverse_optimization_multi} over $\Delta v \in \mathcal{K}$ (gradient: Eq.~\eqref{eq:gradient_derivation})\;
  }
  \KwRet{$\Delta v$ and $\epsilon(c)$, the lowest RMS nearest-neighbor distance between $f(c, \Delta v)$ and $P^*$ over the $K_{\text{out}}$ iterations}\;
}
\BlankLine
\tcp{\normalfont\bfseries\color{black}3. Global solver (outer loop)}
$\epsilon_{\text{best}} \gets \infty$\;
\While{budget of $S$ not exhausted}{
  propose a center $c \in \Omega_{xy}$ with $S$ and move it to the nearest surface point\;
  $(\Delta v, \epsilon) \gets$ \LocalSolve{$c$, $\Delta v_0$}; report $\epsilon$ to $S$\;
  \lIf{$\epsilon < \epsilon_{\text{best}}$}{$\epsilon_{\text{best}} \gets \epsilon$; $\xi^* \gets (c, \Delta v)$}
}
\Return{$\xi^*$}\;
\end{algorithm}

\subsection{Global-to-Local (G2L) Planner}\label{ip_global_generalized_sec}
The local solver of Section~\ref{sec:inv} recovers the target configuration when the correspondence is known and the start is near the contact point, but an arbitrary target shape requires the correspondence to be estimated during planning.
With unknown correspondence, the local solver depends on its initialization.
When the initial palpation center is far from the one that produces the target, for example on a large tissue surface or without an accurate estimate of the contact point, the nearest-neighbor correspondences can be wrong.
The reference points then pull the gradient in conflicting directions, and the solver converges to a poor solution.

Thus, we propose a G2L planner (Algorithm~\ref{generalized_algorithm_1}) to search the palpation center on the surface (2~DOF) with a global strategy, which supplies better initializations.
With each candidate center kept fixed, it then optimizes the palpation vector (3~DOF) with the local solver.
We refer to this joint search of the center and the palpation vector as the 5-DOF problem.
\addpar In each planning mode, the inputs that are not optimized (e.g., the palpation center within a local run) are fixed at their values and removed from the optimization variables rather than bounded by equality constraints.
Each local run uses 30 outer iterations of three trust-region steps (enough to converge). 
The error reported for a strategy is the lowest error achieved by its local refinements.
In addition, the global strategies differ in how they sample the candidate centers.
This trades accuracy against the number of local refinements and the planning time (a key constraint for intraoperative usage). 
To examine this trade-off, we compare four global strategies:
\begin{itemize}
\item \textbf{Branch-and-bound (BNB).} A center-sampled quadtree subdivision of the surface region.
Each subregion is evaluated by a local refinement from its center $c_Q$ and subdivided into four children only if $\min(E(c_Q), E(c_{\text{parent}})) \le E_{\text{best}}$, for subdivision levels 0--3 (at most 85 evaluations).
As $E(c_Q)$ is a sample rather than a lower bound, this is a heuristic without a guarantee of the global optimum.
\item \textbf{Bayesian optimization (BOA).} A Gaussian process with a constant-scaled Mat\'ern kernel ($\nu = 5/2$) models the error over the surface, and the lower confidence bound $\mu(\mathbf{x}) - \kappa\sigma(\mathbf{x})$ ($\kappa = 1.96$) selects the next center (scikit-optimize, 10 evaluations including 5 random initial points).
A large-area variant (Large-area BOA) searches the tissue bounding box extended by 2~mm and projects the candidates onto the surface.
\item \textbf{Grid search (Grid).}
A fixed $3\times3$ grid of candidate centers over the surface region (9 local refinements), a uniform, non-adaptive baseline for the adaptive strategies.
\item \textbf{Random multi-start.} Ten random centers, the same number of local refinements as BOA, as a baseline.
\end{itemize}

\section{Experiments}\label{sec:setup}
In this work, we designed the experiments to verify the platform (Exp-1: calibration and kinematics), the forward model (Exp-2A to Exp-2F: simulated targets, input ablation, phantoms, \textit{ex vivo} tissue, data efficiency and inference time) and the inverse planner (Exp-3A to Exp-3D, with the far-target study as part of Exp-3C).
This section describes the tissues, the data and the metrics, and Section~\ref{sec:results} reports the results.

\begin{figure*}[t]
  \centering
  \includegraphics[width=\textwidth]{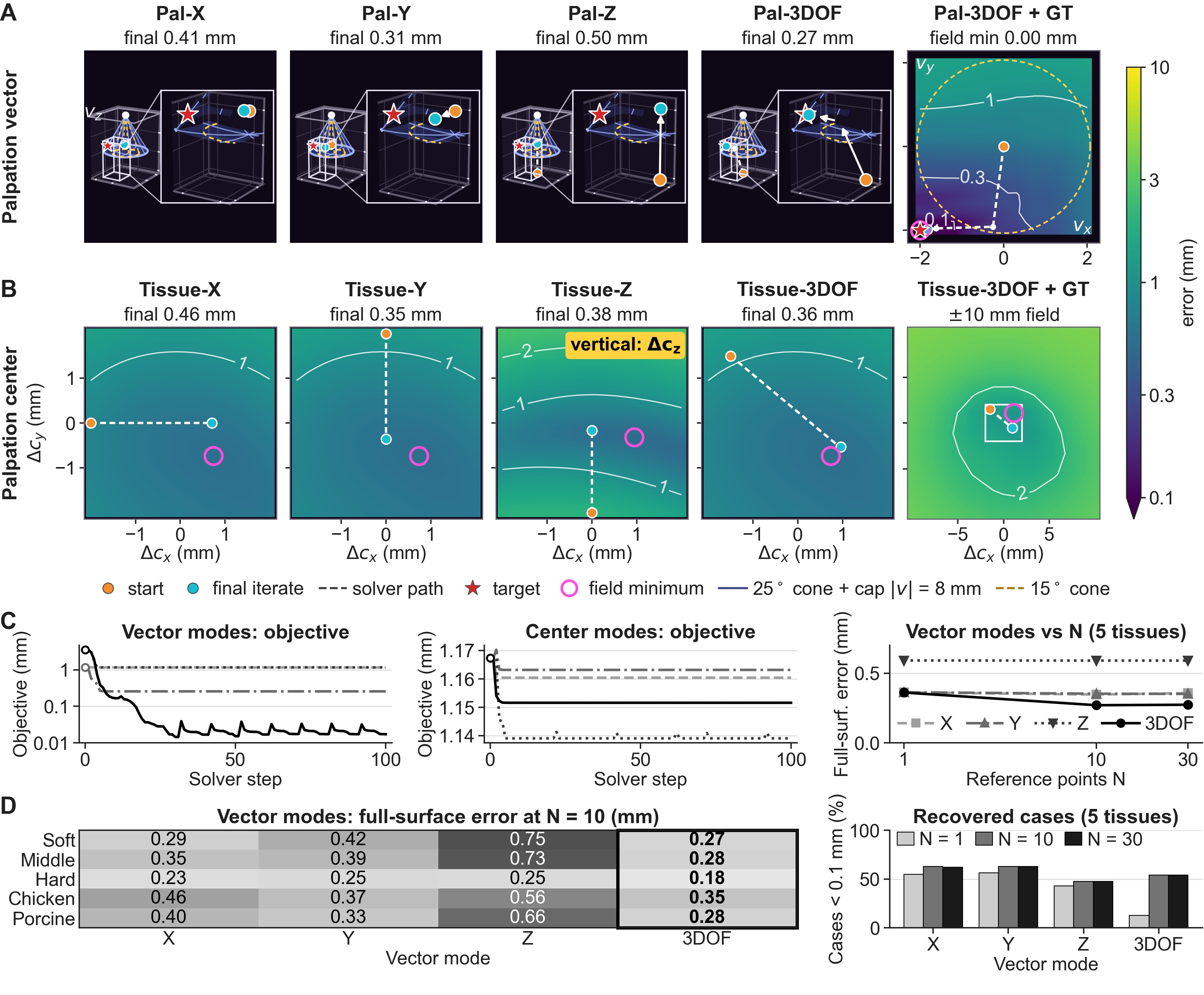}%
  \caption{
  \textbf{Single-variable ablation of the local solver (Exp-3A) and statistics over the five learned tissue models (Exp-3B).}
  Each column optimizes one input group. The other inputs are fixed at their nominal values and removed from the optimization.
  Target: MLP-predicted surface for the palpation vector $(-2,-2,-6)$~mm (soft phantom, $N=10$, $10\times10$ iterations).
  (A)~Palpation-vector modes, starting at $(0,0,-12)$~mm (nominal $(0,0,-6)$~mm plus an offset of $(0,0,-6)$~mm, outside the feasible set) in Pal-Z and Pal-3DOF and at the nominal vector in Pal-X and Pal-Y: whole feasible set (left; contact point at the apex, $25^\circ$ cone closed by the cap $|v|=8$~mm, $15^\circ$ cone dashed, plane $v_z=0$ on top; the per-component box limits, $\pm10$~mm, lie outside the view) with the zoom box, and 3D zoom of the box (right, same view direction; ticks every 2~mm in $v_x$, $v_y$ and 3~mm in $v_z$, $v_z$ compressed): solver path with arrows from the start (orange) to the final iterate (cyan), target (red star); values above the tiles: fit error at the final iterate.
  Pal-3DOF + GT: brute-force error field ($20^3$ grid) minimized over $v_z$, with the projected path. Its minimum (ring, 0.00~mm) lies at the target.
  (B)~Palpation-center modes on the brute-force error field of the center ($\pm2$~mm, slice $\Delta c_z=0$; Tissue-Z: slice $\Delta c_y=0$, vertical axis $\Delta c_z$; + GT: $\pm10$~mm field, square: $\pm2$~mm window; ring: minimum of the shown slice).
  For visibility, the paths in B are illustration solver runs with the same settings started 2~mm from the contact point (Tissue-X: $\Delta c_x=-2$~mm, Tissue-Y: $\Delta c_y=2$~mm, Tissue-Z: $\Delta c_z=-2$~mm, Tissue-3DOF: $(\Delta c_x, \Delta c_y) = (-1.5, 1.5)$~mm, $z$ on the surface). They reach the final iterates of the runs started at the contact point to within 0.03~mm, and the values above the tiles are their fit errors.
  Error fields: shape error of the brute-force samples (nearest-neighbor RMS distance to the target, evaluated on the same surface points), one logarithmic color scale. The fit error at the reference points has a sampling floor of about 0.25~mm.
  (C)~Solver objective (RMS of the point errors at the reference points) over all trust-region steps (peaks: restarts at each outer iteration) and full-surface error of the palpation-vector modes versus $N$ (mean over the five learned tissue models).
  (D)~Palpation-vector modes: full-surface error at $N=10$ for every tissue (left; value in each cell, darker = larger) and share of cases with a full-surface error below 0.1~mm (right). The palpation-center modes are reported in the text.
  }
  \label{fig_official_5}
\end{figure*}

\subsection{Specimens and Data}
\subsubsection{Phantom models}
Three phantoms were designed with silicone (Silicone 40A, Formlabs), each with a hollow layer of a different thickness to obtain three compliance levels: soft (2.0~mm hollow layer), middle (6.0~mm) and hard (no hollow layer) (Fig.~\ref{fig_official_4}A).
The ROI was $16\times16$~mm for the soft and middle phantoms and $10\times10$~mm for the hard phantom, whose deformation is small.
The point clouds were downsampled with a grid filter (step of one fifteenth of the smallest scan extent, about 0.6~mm). 
The test data were collected on the same pre-deformed surface with tool orientations different from the training ones: tilting angles from $-21^\circ$ to $-3^\circ$ ($6^\circ$ steps), sweeping angles from $-24^\circ$ to $+24^\circ$ ($12^\circ$ steps) and the same commanded travel.

\noindent
\subsubsection{\textit{Ex vivo} tissue models}
Chicken and porcine tissue were used with the same protocol.
As the \textit{ex vivo} surface does not always recover its shape, each palpation site was used for one tilting angle only (with all sweeping angles), and the palpation centers were placed on a $2\times3$ grid with 10~mm spacing within the pre-scan of about $37\times37$~mm.
The ROI was $10\times10$~mm, centered on each site, so the ROIs of neighboring sites did not overlap.
The test data were collected at tool locations on the specimens different from the training ones.

\noindent\textbf{Pre-deformed reference for \textit{ex vivo} tissue.}
\label{sec:exv_reference} 
The sweeping angles of one palpation center were palpated consecutively, and the \textit{ex vivo} surface did not fully recover between the trajectories (drift and dents of about 0.2--0.55~mm near the palpation center, see the appendix, Section~\ref{sec:app_data}).
The pre-deformed surface of every \textit{ex vivo} trajectory was thus taken from the pre-scan before it (tooltip 1.6~mm above the contact point), with the tool removed by the mask of Section~\ref{sec:label_occlusion}.
This reduced the mean label magnitude at zero commanded penetration from 0.38 and 0.46~mm to 0.11 and 0.12~mm (chicken, porcine), the level of the phantoms (0.07--0.14~mm).

\subsubsection{Simulated target shapes (synthetic data)}
To test the model (model generalization capability) and the planner on shapes that differ from the training data, target shapes were generated on the OCT surfaces of the five tissues with a Gaussian deformation along the palpation direction,
\begin{equation}
\begin{aligned}
p^*_k &= p_k + \hat{v} \sum_{i} A_i \exp\left(-\frac{(r_k - \mu_i)^2}{2\sigma_i^2}\right), \\
r_k &= \| p_k - p_{\text{center}} \|_2,
\end{aligned}
\label{func_target}
\end{equation}
where $\hat{v}$ is the unit palpation direction, $r_k$ the distance of surface point $p_k$ from the palpation center, and $A_i$, $\mu_i$, $\sigma_i$ the amplitude, radial offset and width of component $i$.
All experiments use one component.
The planning targets are centered on the palpation center ($\mu_1 = 0$).
The forward study uses $\mu_1 = 1$~mm, $\sigma_1 = 1.5$~mm and an amplitude proportional to the palpation depth, $A_1 = k\|v\|$, where $k$ is the amplitude factor and $v$ the unnormalized palpation vector.
With $k \le 1$, the peak displacement does not exceed the penetration depth, as for a surface that follows the tooltip.

Particularly, this target is a local depression of controllable depth and width, for example the indentation used to stabilize or expose tissue at a planned instrument site.
It is also a simple model of a desired local tissue displacement that can be varied systematically.
Sums of these components can approximate smooth surfaces of arbitrary form, so the Gaussian family spans a controlled range of target shapes beyond those in the training data.
For the forward study, 1000 palpation configurations per tissue (10 tilting angles, 10 sweeping angles and 10 depths) were combined with three Gaussian deformation models (Gaussian One, Two and Three with amplitude factors 1/3, 2/3 and 1, i.e., peak displacements of up to 2.7, 5.3 and 8~mm) on pre-deformed surfaces downsampled to about 1000 points.
This gave 0.43--0.77 million labeled points per tissue and Gaussian model.
The models trained on the OCT measurements, not these Gaussian models, served as tissue-specific simulators for the inverse planner.

\subsection{Evaluation Metrics}

\begin{figure*}[t]
\centering
\includegraphics[width=\textwidth]{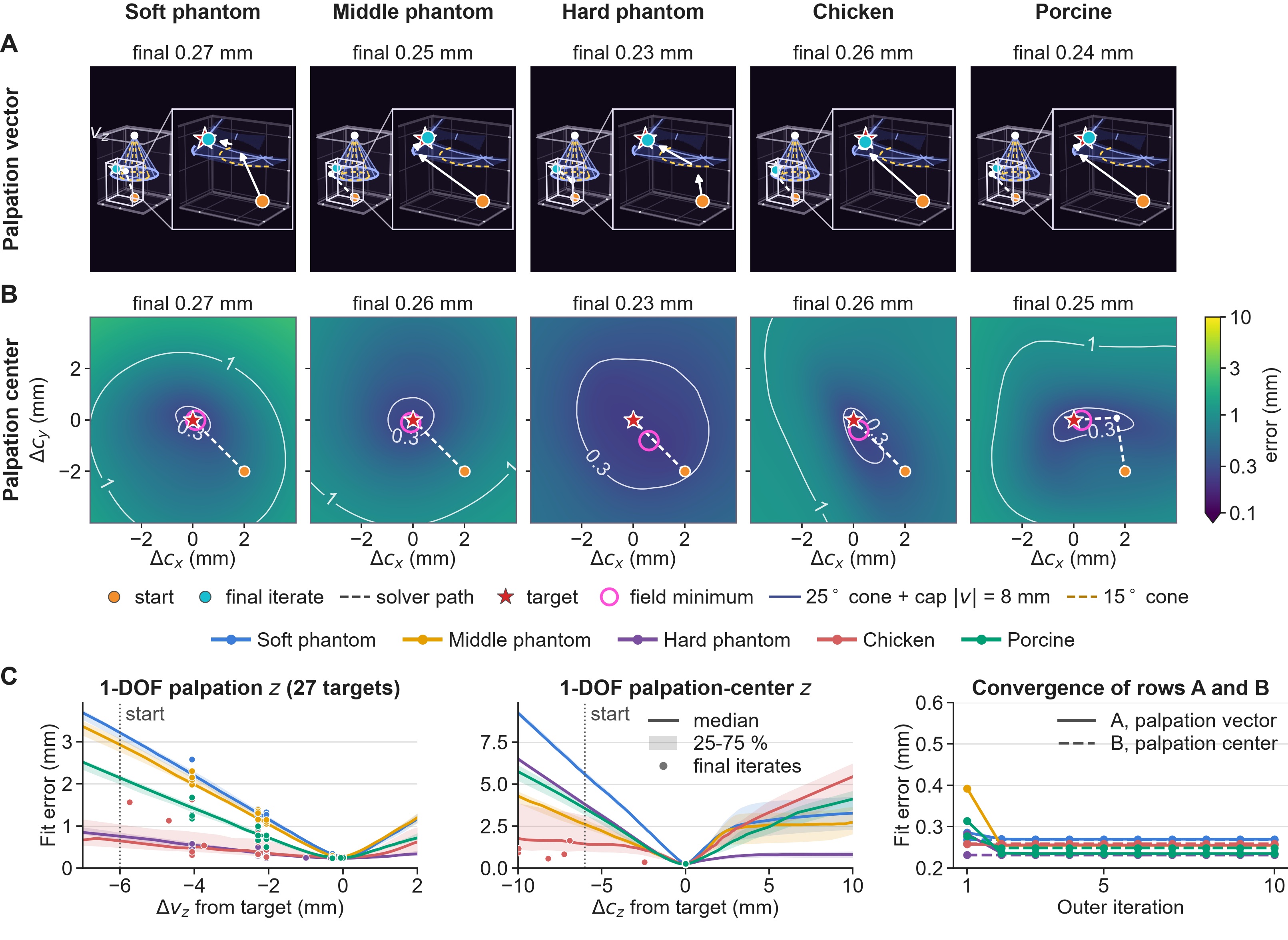}
\caption{\textbf{Local inverse solver across the five learned tissue models (Exp-3B).}
 Columns: soft, middle and hard phantoms, chicken and porcine tissue. (A)~3-DOF palpation-vector solver run (settings of Exp-3A): whole feasible set (left; $25^\circ$ cone closed by the cap $|v|\le8$~mm, $15^\circ$ cone dashed) with the zoom box, and 3D zoom of the box (right, same view direction; ticks every 2~mm in $v_x$, $v_y$ and 3~mm in $v_z$, $v_z$ compressed): path with arrows from the start $(0,0,-12)$~mm (nominal vector $(0,0,-6)$~mm plus offset $(0,0,-6)$~mm, orange) to the final iterate (cyan); target $(-2,-2,-6)$~mm (red star). (B)~3-DOF palpation-center solver run ($c_x$, $c_y$; $c_z$ fixed) of one Exp-3B case per tissue (start offset $(2,-2)$~mm, palpation vector fixed at the target vector; target vectors: soft $(-2,-2,-6)$, middle and hard $(-2,2,-2)$, chicken $(2,0,-2)$, porcine $(0,2,-4)$~mm; red star: true center) on the fit-error field of that case (plane $\Delta c_z=0$, computed with the trained model; ring: field minimum).
The paths shown are one run per tissue (the longest for the phantoms and porcine tissue). All 135 runs returned to the true center.
Near its minimum the fit error is flat at the sampling floor (about 0.25~mm), so the field minimum can lie up to 1~mm from the final iterate (hard phantom).
Values above the tiles: fit error at the final iterate. (C)~Error profiles along the depth components, which show how well the depth of the palpation vector and of the palpation center are determined by the target shape: 1-DOF solver runs over the 27 Exp-3B target vectors per tissue, fit error along the palpation-vector $z$ component and along the palpation-center $z$ component (offset from the target; median and 25--75\,\% band per tissue, the other inputs at their target values, constraints not applied), with the final iterates of the 27 solver runs (dots, start at $-6$~mm). Runs whose target lies outside the $25^\circ$ cone stop at the cone.
Right: fit error per outer iteration of the solver runs in A (solid) and B (dashed). $N=10$, MLP target, $10\times10$ iterations.}
\label{fig:appendix_opt_config}
\end{figure*}

\subsubsection{Forward model}
The main evaluation metric of the forward model is the point error, i.e., the $L_2$ norm of the difference between the predicted and the labeled displacement (equivalently the distance between the 3D predicted and the measured post-deformed point), computed for three random seeds and reported as its mean (mean absolute error, MAE) and root mean square (RMSE) over all test points.

\subsubsection{Inverse planner}
We use three metrics, which differ in which points are compared and in whether they use the point correspondence.
The fit error is the RMS nearest-neighbor distance between the predicted and the target surface at the reference points, which the solver minimizes.
Because the target points do not coincide with the sampled points of the predicted surface (about 0.6~mm point spacing), even the true configuration has a fit error of 0.23--0.27~mm (Table~\ref{ip_exp_generalized_test}).
We refer to this lower limit as the sampling floor.
The G2L stage ranks its candidate centers by the same fit error.

The full-surface error compares each predicted surface point with its own target point, i.e., the point-to-point distance over all surface points.
It uses the point correspondence and is therefore applied when the target was generated with a known palpation (Exp-3B and the model-error test of Exp-3D).
The shape error compares each target point with the nearest point of the predicted surface, evaluated on a 0.075-mm grid, and is reported as the mean distance.
It compares only the shapes, without correspondence, and is therefore the primary metric of the G2L experiments (Exp-3C and the far-target study), in which the correspondence is unknown.

Each G2L strategy runs several local refinements, and the lowest shape error is reported. 
Algorithm~\ref{generalized_algorithm_1} selects the refinement by the fit error instead, which gave a shape error at most 0.01~mm higher on average (0.03~mm for Large-area BOA), so this choice changes the comparison by at most 0.03~mm.
To compare the strategies, we also report how often each one found the best plan, i.e., the fraction of cases where its shape error was within 0.05~mm of the lowest shape error of all strategies, and how many local refinements it needed.

\section{Results}\label{sec:results}
\subsection{Exp-1: Calibration and Kinematics Verification}
\subsubsection{Calibration verification}
The calibration used OCT scans of the markers in 42 robot poses that cover positions and orientations, in the palpation scan setting.
The in-sample residual was $0.25 \pm 0.13$~mm, and on an independent set of 20 poses it was $0.49 \pm 0.19$~mm (Fig.~\ref{fig_official_2}C).

\subsubsection{Kinematics verification}
After system calibration, we performed the kinematics testing to evaluate the end-to-end system performance (separate from the data collection).
It used the $512\times512$ scan setting and its own calibration with the same procedure (20 poses, Fig.~\ref{fig:appendix_calib_config}D,E).
To verify the tooltip positioning, we placed a marker plate with three cylindrical markers (center spacing $\sim$6.0~mm) at three heights (low, middle and high, with marker tops 0.8 and 1.1~mm apart).
The marker centers were labeled in a pre-scan (serving as targets), and the tooltip was commanded to each marker with nine orientations (sweep $-25^\circ$, $0^\circ$, $+25^\circ$ $\times$ tilt $-25^\circ$, $-20^\circ$, $-15^\circ$).
It stopped 2.0~mm from the marker center along the tool $y$ axis so that the complex-conjugate artifact of the tool did not overlap the marker.
An OCT volume was acquired at every target, and the tooltip position was measured automatically.
The marker centers were detected by circle fitting in the pre-scan, and the tool surface was segmented as the points above the pre-scan profile (Fig.~\ref{fig:appendix_kin_processing} in the appendix).

The OCT mirror images (complex-conjugate artifacts) of the tool parts above the depth window were removed with the tooltip model at the commanded pose, and the tooltip was taken as the mean of the tool points closest to the marker.
The cases without a measurable tooltip were excluded (73 of 81 cases remained).
The tooltip error, i.e., the distance between the measured and the planned tooltip, was 1.07~mm on average (RMSE 1.14~mm, maximum 1.91~mm) and similar at the three heights (Table~\ref{exp_kinematics}).

\begin{table}[t]
\centering
\caption{Kinematics verification: tooltip error measured with OCT}
\label{exp_kinematics}
\footnotesize
\setlength{\tabcolsep}{9pt}
\begin{tabular}{@{}lcccc@{}}
\toprule
& & \multicolumn{3}{c}{\textbf{Tooltip error (mm)}} \\
\cmidrule(lr){3-5}
\textbf{Position} & $n$ & \textbf{Mean} & \textbf{RMSE} & \textbf{Max} \\
\midrule
Low    & 26 & 1.07 & 1.16 & 1.91 \\
Middle & 25 & 1.05 & 1.13 & 1.69 \\
High   & 22 & 1.08 & 1.11 & 1.56 \\
\midrule
All    & 73 & 1.07 & 1.14 & 1.91 \\
\bottomrule
\end{tabular}
\tablenote{\textit{Note:} Distance between measured and planned tooltip positions (2.0~mm from the marker center along the tool $y$ axis), measured with OCT; $n$: valid cases of 27 targets per height.}
\end{table}

\subsection{Exp-2: Forward Prediction}
\label{sec:fp_results}
\begin{figure*}[t]
  \centering
  \includegraphics[width=\textwidth]{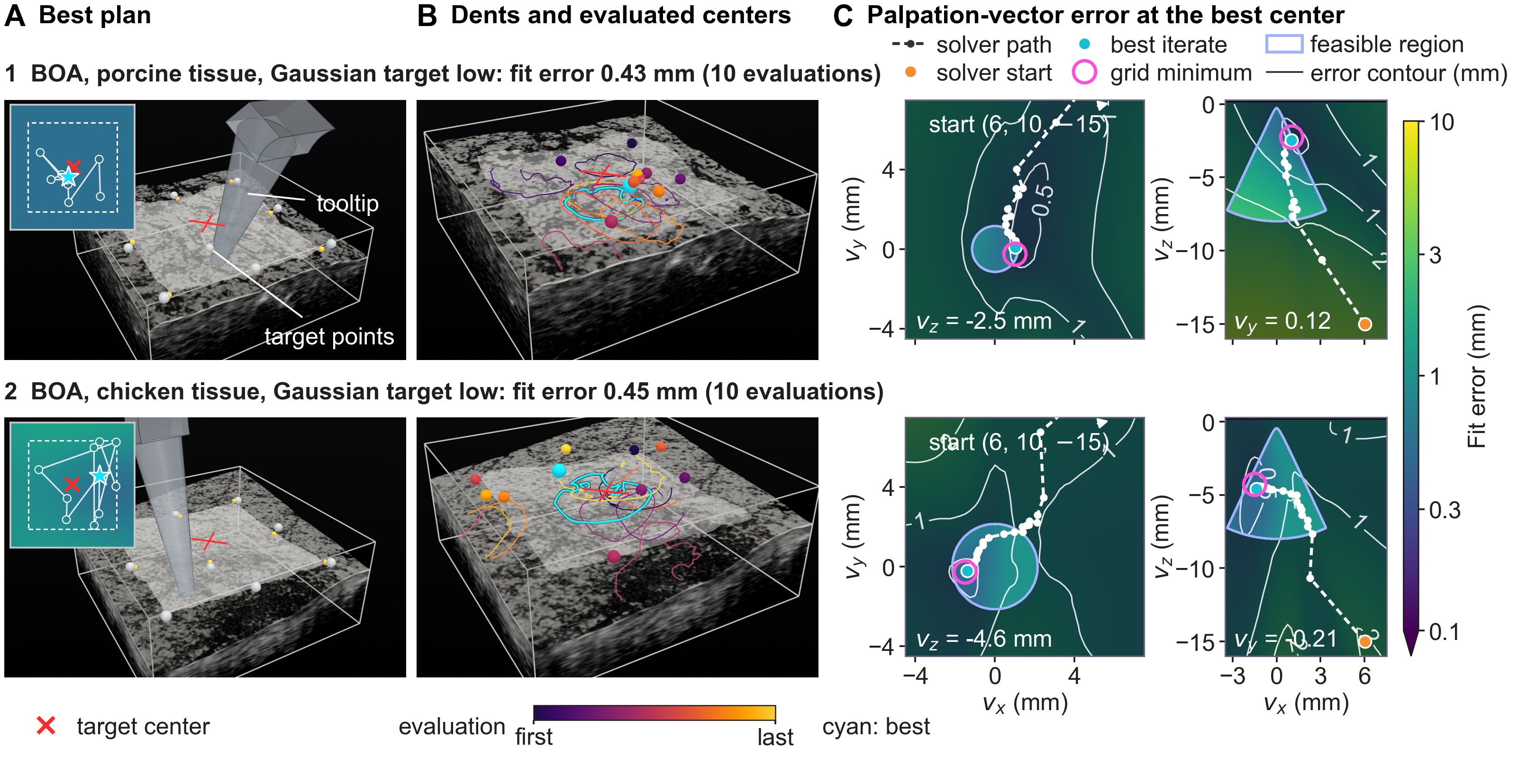}%
  \caption{\textbf{Global-to-local planning: two examples on \textit{ex vivo} tissue.}
    Rows: (1)~BOA on porcine tissue (10 evaluations, fit error 0.43~mm) and (2)~BOA on chicken tissue (10 evaluations, fit error 0.45~mm), Gaussian target (low, Exp-3C settings), the runs of Fig.~\ref{fig:appendix_g2l_tissues}, planned with the deployed models of Table~\ref{tab:baselines}. 
    (A)~Best plan: tooltip CAD model at the planned palpation (center plus palpation vector, semi-transparent), predicted post-deformed surface (light gray), target reference points ($3\times3$, light gray spheres) and their nearest predicted points (gold); red cross: target center (the palpation center of the Gaussian target); top left: global search map in top view (Gaussian-process interpolation of the fit errors of the evaluated centers, as in Fig.~\ref{fig:appendix_g2l_tissues}A; dashed: scanned surface region; dots: evaluated centers colored by their fit error and joined in evaluation order; cyan star: best center; color scale of panel C). The background is the measured \emph{pre-deformed} OCT volume of each tissue (grayscale; the two front faces show the B-scan cross-sections, i.e., the tissue below the surface), because the Gaussian targets are synthetic and have no measured deformed volume, so the deformation is shown only by the predicted surface. 
    (B)~Predicted dents of all evaluations, each outlined at 70\% of its depth (color: evaluation order, as the center markers; cyan: best), and the evaluated centers joined in evaluation order. 
    (C)~Fit error over the palpation vector at the best center, evaluated on a 0.25-mm grid and sliced through the best vector (markers in the legend). The darkened area is infeasible (outside the 25\textdegree{} cone or $|v|>8$~mm). The BNB and BOA searches on the soft phantom are shown in Fig.~\ref{fig:appendix_g2l_tissues}C, targets away from the initial palpation center in Fig.~\ref{fig:far_target}. Fit error: RMS nearest-neighbor distance between the target reference points and the predicted surface.
    }
  \label{fig_official_6}
\end{figure*}

\begin{figure*}[tp]
\centering
\includegraphics[width=\textwidth]{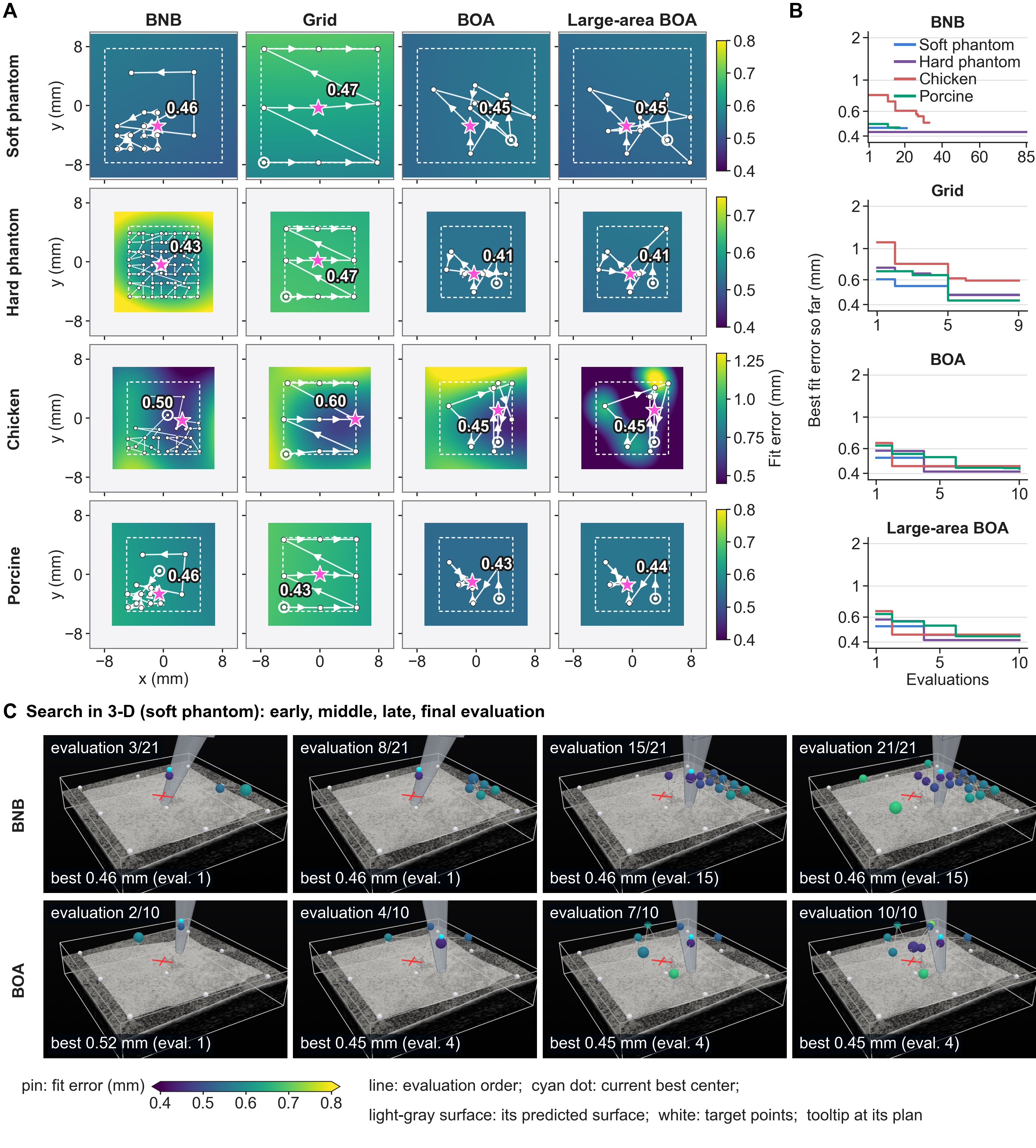}
\caption{
    \textbf{Global-to-local search across the learned tissue models (Exp-3C settings; Gaussian target, low; target palpation vector $(-0.1,-0.1,-8)$~mm).}
    (A)~Search maps of BNB, Grid ($3\times3$), BOA and Large-area BOA for the soft and hard phantoms, chicken and porcine tissue{}: Gaussian-process interpolation of the fit errors of the evaluated candidate centers after local refinement (center fixed, 30 outer iterations of three trust-region steps), drawn over the scanned surface region (dashed) plus 2~mm (the Large-area BOA domain); coordinates relative to the center of the surface region, same extent in all tiles; S (open circle): start, the first evaluation; white dots with arrowheads: candidate centers in evaluation order; magenta star: best center found, with its fit error (mm); red cross: target center (palpation center of the Gaussian target, the surface mean); one linear color scale per row. 
    (B)~Best fit error found so far versus the number of evaluations (line colors match the row titles). 
    (C)~The BNB and BOA searches on the soft phantom (Gaussian target low, Exp-3C) in 3D after an early, a middle, a late and the final evaluation: evaluated centers as pins colored by their fit error and joined in evaluation order, current best center (cyan dot), target center (red cross), its predicted post-deformed surface (light gray), the target reference points (white) and the tooltip at its plan; background: the measured pre-deformed OCT volume (grayscale; the Gaussian target has no measured deformed volume).
    All values are fit errors (RMS nearest-neighbor distance between the $3\times3$ reference points and the predicted surface). The statistics in Table~\ref{ip_global_generalized} use the shape error.
    }
\label{fig:appendix_g2l_tissues}
\end{figure*}

With the platform verified, we evaluated the forward model on simulated targets, phantoms and \textit{ex vivo} tissue.  

\subsubsection{Accuracy on simulated targets with exact labels (Exp-2A)}
In this test, the labels are displacements computed from a known deformation model rather than measured, so they contain no measurement noise, and the models were trained and tested on separate palpation configurations of the same simulated data.
The Gaussian One, Two and Three are synthetic deformations of the measured surface of each tissue. Every point moves along the palpation direction by a Gaussian function of its distance from the palpation center, with a peak of 1/3, 2/3 and 1 times the penetration depth (up to 2.7, 5.3 and 8~mm). 
They test whether the network learns a known deformation. 
On these targets, the MAE for test palpation configurations was 0.014--0.029~mm for Gaussian One, 0.020--0.040~mm for Gaussian Two and 0.024--0.055~mm for Gaussian Three (Table~\ref{fp_shape_generalization_test}), and the error grew with the deformation amplitude.

\subsubsection{Ablation of inputs and network depth (Exp-2B)}
To test the contribution of each input and of the network depth, we trained models with palpation-only, tissue-only and combined inputs and with one to four hidden layers on the synthetic Gaussian Three labels (exact ground truth) with a grouped split by palpation configuration (Table~\ref{fp_ablation_phase_I}).

With palpation-only inputs, the same palpation could be mapped to different displacements at different points, and with tissue-only inputs, the same point would have to be mapped to different displacements for different palpations.
Both single-input models thus had large errors (RMSE 0.92--1.33~mm with palpation-only and 0.83--1.56~mm with tissue-only inputs).
The combined input reduced the RMSE to 0.15--0.33~mm with one hidden layer and to 0.06--0.08~mm with two to four layers.
Thus, both inputs and more than one hidden layer are needed, whereas more than two layers brought only small gains (at most 0.011~mm, mostly within the seed variation).

\subsubsection{Accuracy on phantoms with real datasets (Exp-2C)}
We trained the forward models on the phantom data with the six combined inputs (palpation vector and center-to-point vector).
The training and validation curves over the 60 epochs are shown for all tissues in Fig.~\ref{fig_official_4}B.
On the test data, with tool orientations different from training, the point error was $0.14 \pm 0.21$~mm (soft), $0.13 \pm 0.21$~mm (middle) and $0.10 \pm 0.13$~mm (hard) (mean $\pm$ SD, averaged over three seeds, Table~\ref{fp_shape_generalization_test}).
Fig.~\ref{fig_official_4}C shows the error distribution of the first seed.
These errors were 74\%, 77\% and 39\% lower than the depth-mean baseline, which predicts the mean training displacement for the commanded penetration depth (0.54, 0.56 and 0.16~mm), and the mean error was below 3\% of the maximum penetration depth.

\subsubsection{Accuracy on \textit{ex vivo} tissue of real datasets (Exp-2D)}
At the testing tool locations, the point error was $0.34 \pm 0.32$~mm (chicken) and $0.26 \pm 0.25$~mm (porcine), averaged over three seeds.
These errors were 11\% lower than the depth-mean baseline for both tissues (0.39 and 0.30~mm), and the label noise was 0.11--0.12~mm (Section~\ref{sec:exv_reference}).
To test whether the smaller \textit{ex vivo} ROI explains the higher error, we evaluated the soft and middle phantoms over the same central $10\times10$~mm ROI. 
Their errors were 0.18 and 0.17~mm (mean over three seeds), so the smaller ROI, which contains a larger share of strongly deformed points near the tool, accounts for part of the gap to \textit{ex vivo} tissue.

\begin{table}[t]
\centering
\caption{Forward prediction error of the MLP and baseline models on the test data (MAE, mm)}
\label{tab:baselines}
\scriptsize
\setlength{\tabcolsep}{2.4pt}
\begin{tabular}{@{}l>{\columncolor{gray!15}}ccccccc@{}}
\toprule
\textbf{Tissue} & \textbf{MLP} & \textbf{Elastic} & \textbf{GBT} & \textbf{k-NN} & \textbf{GP} & \textbf{Depth-mean} & \textbf{Label noise} \\
\midrule
Ph.\ soft   & \textbf{0.140} & 0.276 & 0.143 & 0.171 & 0.177 & 0.539 & 0.085 \\
Ph.\ middle & \textbf{0.131} & 0.280 & 0.138 & 0.169 & 0.166 & 0.559 & 0.135 \\
Ph.\ hard   & 0.099 & 0.154 & \textbf{0.097} & \textbf{0.097} & 0.198 & 0.162 & 0.065 \\
Chicken     & 0.334 & 0.321 & \textbf{0.318} & 0.346 & 0.326 & 0.386 & 0.107 \\
Porcine     & 0.261 & 0.269 & \textbf{0.250} & 0.262 & 0.424 & 0.297 & 0.117 \\
\bottomrule
\end{tabular}
\tablenote{\textit{Note:} MLP: deployed model (first seed; three-seed means 0.142, 0.129, 0.099, 0.344, 0.263~mm).
Elastic: rigid punch on an elastic half-space \cite{sneddon1965relation}, displacement $\alpha\delta g(\rho/a)$ ($\delta$: commanded penetration, $\rho$: distance from the palpation axis) with $a=a_0+a_1\delta$ fitted per tissue.
GBT: gradient-boosted trees. k-NN: $k=10$. GP: RBF kernel, 3000 samples.
Label noise: mean label magnitude at zero penetration.}
\end{table}

\subsubsection{Baselines and label noise}
To verify that a neural network is needed for shape prediction, we compared the proposed MLP with conventional models.
Table~\ref{tab:baselines} compares the MLP with a physics-based model and three standard regressors trained on the same data, with the same six inputs and three outputs: gradient-boosted trees (GBT), a strong general-purpose regressor for low-dimensional inputs, and two non-parametric methods, $k$-nearest neighbors and a Gaussian process.
These models aim to verify whether a neural network is needed for this mapping.

First, the physics-based reference is the classical contact-mechanics model of indentation, a rigid punch on a linear-elastic half-space \cite{sneddon1965relation}, which needs only three fitted parameters per tissue and no finite element mesh.
On the phantoms, the MLP reduced the error from 0.28~mm for the fitted elastic model to 0.13--0.14~mm (from 0.15 to 0.10~mm on the hard phantom).
Gradient-boosted trees reached a similar accuracy but are piecewise constant and provide no gradient for the inverse planner. k-NN regression and a Gaussian process were less accurate, except k-NN on the hard phantom.

On \textit{ex vivo} tissue, the label noise was 0.11--0.12~mm (mean label magnitude at zero commanded penetration), and the MLP and the fitted elastic model were about equally accurate (chicken 0.33 versus 0.32~mm, porcine 0.26 versus 0.27~mm).
Gradient-boosted trees were marginally more accurate (0.32 and 0.25~mm).
Within 3~mm of the palpation axis, where the deformation is largest, the MLP (mean over three seeds) was more accurate than the elastic model (chicken 0.34 versus 0.46~mm, porcine 0.27 versus 0.34~mm) and less accurate farther away (0.34 versus 0.29~mm and 0.26 versus 0.25~mm).

For each test case, the MLP was less accurate on chicken tissue (113 of 180 cases, Wilcoxon $p=0.002$) and not significantly different on porcine tissue (Wilcoxon $p=0.10$).
These errors did not depend on the training procedure. Retraining with standardized inputs and early stopping on a validation split grouped by configuration, or learning a residual on top of the elastic model, changed the errors by at most 0.01~mm.
Thus, the MLP was more accurate than the elastic model on all three phantoms, and it provides gradients for the inverse planner.
On \textit{ex vivo} tissue, its advantage was limited to the region near the tool, and over the whole surface the elastic model, with only three fitted parameters, was comparable.

\subsubsection{Data efficiency, extrapolation and transfer (Exp-2E)}
To test how much training data the model needs, how far it extrapolates in depth and whether it transfers between tissues, we retrained it under three conditions.
With 10, 25, 50 and 100\% of the training configurations (same training procedure, two seeds), the test error was 0.22, 0.19, 0.15 and 0.14~mm for the soft and middle phantoms, whereas on \textit{ex vivo} tissue it changed little beyond a quarter of the configurations (chicken 0.33--0.36~mm, porcine 0.26--0.27~mm for 25--100\%).
Models trained only on penetrations up to 4.8~mm were 10--11\% less accurate on the phantoms at 5.6--6.4~mm (0.23 versus 0.21~mm on the soft phantom).
A soft-phantom model fine-tuned with 10\% of the middle-phantom configurations reached 0.15~mm (0.20~mm without fine-tuning, 0.21~mm when trained from scratch on the same data), but transfer to the much stiffer hard phantom failed (1.36~mm without fine-tuning, 0.19~mm with fine-tuning versus 0.14~mm from scratch).

\subsubsection{Model inference time (Exp-2F)}
Over 1000 repetitions per learned tissue model, a prediction took $0.55 \pm 0.06$, $1.43 \pm 0.11$ and $3.62 \pm 0.23$~ms for surfaces of about 9.9k, 39k and 109k points, plus $0.36$, $1.29$ and $4.21$~ms of preprocessing, i.e., inputs and copying them to the GPU (RTX A2000).

\subsection{Exp-3: Inverse Planning}
Using the forward models of Exp-2, we evaluated the local solver and the global-to-local (G2L) planner.
In all experiments, the learned models of the five tissues served as tissue-specific simulators.
In Exp-3A and Exp-3B, the targets were predicted by these models from known palpation vectors, so the true solution was known exactly and only the solver was tested.
In Exp-3C, the targets were synthetic Gaussian deformations of the measured surfaces, which the learned models do not reproduce exactly.
In Exp-3D, the targets were measured OCT shapes, so the test also includes the error of the learned model and of the measurement.
The correspondence between the target and the reference points was known in Exp-3A, Exp-3B and Exp-3D, and unknown in Exp-3C.
With known correspondence and a start near the contact point, the local solver recovered the target to the sampling floor of the fit error (Exp-3A, Exp-3B) and the commanded palpation vector from measured shapes of the softer phantoms (Exp-3D).
With unknown correspondence or a poor start, however, the global stage was needed (Exp-3C, Exp-3D).

\subsubsection{Single-variable ablation study \textbf{(Exp-3A)}}
To test which inputs the solver can recover, one variable group was optimized at a time with the other inputs fixed at their nominal values (Fig.~\ref{fig_official_5}).
The target was the MLP-predicted surface of a known palpation configuration of the soft phantom (palpation vector $(-2,-2,-6)$~mm).
The solver started from the nominal palpation vector $(0,0,-6)$~mm. When the $z$ component was optimized, an initial offset of $(0,0,-6)$~mm was added, giving $(0,0,-12)$~mm outside the feasible set.
All runs used a $10\times10$ reference grid.

At the final iterate, optimizing a single palpation-vector component left errors of 0.31--0.50~mm, whereas optimizing all three reduced the error to 0.27~mm, the sampling floor of the fit error, which means the target was recovered.
Optimizing a single component of the palpation center, with the palpation vector fixed at its nominal value, left 0.35--0.47~mm, and optimizing the center in $x$ and $y$ left 0.36~mm.
The brute-force error field of the palpation vector explains the remaining errors of the single palpation-vector-component modes.
The field is zero only at the target vector, which generated the target surface.
With only one component optimized, the fixed components that differ from the target keep the solver from this zero, so the remaining error is due to them rather than to a local minimum.
The fit error of the joint optimization, 0.27~mm, is not zero as it is measured at the reference points, which do not coincide with the points of the predicted surface.

\subsubsection{Local solver across tissues and reference-grid sizes \textbf{(Exp-3B)}}
Exp-3B extends Exp-3A (Fig.~\ref{fig:appendix_opt_config}) from one target on the soft phantom to 27 target vectors ($x,y\in\{-2,0,2\}$~mm, $z\in\{-6,-4,-2\}$~mm) on all five learned models, and varies the reference grid, i.e., the $N\times N$ points at which the fit error is evaluated.
As in Exp-3A, the target was the MLP-predicted surface of the target vector, and one variable group was optimized at a time (Table~\ref{ip_exp_generalized_test}). 
Increasing the grid from $N=1$ to $N=10$ reduced the full-surface error, averaged over all modes and tissues, from 0.37 to 0.22~mm, whereas $N=30$ brought no further improvement (0.23~mm).
With a single reference point, the solver matched that point (mean fit error 0.31~mm) but not the surrounding surface.

At $N=10$, optimizing all three palpation-vector components gave a lower full-surface error than any single component (0.27 versus 0.35--0.59~mm), although this mode started farthest from the target.
With the palpation vector at its target value, the palpation-center modes recovered the target surface almost exactly (0.00~mm), except the center height on chicken tissue (1.18~mm).
Overall, 2,225 of the 3,240 cases reached a full-surface error below 0.1~mm, with the lowest errors on the hard phantom (0.11~mm at $N=10$) and the highest on chicken tissue (0.37~mm).
In further runs of the 3-DOF palpation-vector mode, five initial palpation vectors 4.4--9.9~mm away from the target reached the same final error for $N\ge10$, except for some starts on chicken tissue that ended in local minima.

\begin{table}[t]
\centering
\caption{Global-to-local planning with Gaussian targets (Exp-3C): mean shape error per tissue over 27 cases (mm, best per row in bold)}
\label{ip_global_generalized}
\scriptsize
\setlength{\tabcolsep}{3.4pt}
\begin{tabular}{@{}lccccc@{}}
\toprule
\textbf{Tissue} & \textbf{Local} & \textbf{BNB} & \textbf{BOA} & \textbf{Grid} & \textbf{Random} \\
\midrule
Ph.\ soft & 0.57 & \textbf{0.50} & 0.51 & 0.53 & 0.57 \\
Ph.\ middle & \textbf{0.51} & 0.52 & 0.57 & \textbf{0.51} & 0.59 \\
Ph.\ hard & 0.53 & 0.50 & \textbf{0.49} & 0.53 & 0.54 \\
Chicken & 0.66 & \textbf{0.51} & 0.52 & 0.61 & 0.57 \\
Porcine & 0.57 & \textbf{0.51} & \textbf{0.51} & 0.55 & 0.55 \\
\midrule
All (mean) & 0.57 & \textbf{0.51} & 0.52 & 0.55 & 0.56 \\
Best found (\%) & 49 & \textbf{90} & 79 & 59 & 41 \\
\bottomrule
\end{tabular}
\tablenote{\textit{Note:} Shape error: mean nearest-neighbor distance from the target points to the predicted surface (0.075-mm grid, sampling floor 0.03~mm), lowest over the local refinements of each strategy.
Mean local refinements per case: BNB 38, BOA 10, Grid 9, Random 10.
Best found: share of the 135 cases within 0.05~mm of the best strategy.
Target settings and per-amplitude results: Table~\ref{ip_global_generalized_amp} in the appendix.}
\end{table}

\subsubsection{Global-to-local planning \textbf{(Exp-3C)}}
While Exp-3A and Exp-3B tested the local solver with known correspondence, Exp-3C tested the G2L planner with unknown correspondence on Gaussian target shapes.
The targets combined three Gaussian amplitudes with nine target palpation vectors on each of the five tissues (135 cases, Table~\ref{ip_global_generalized}).
Started from the nominal palpation center, the local solver reached a mean shape error of 0.57~mm.
The global stage lowered this error to 0.51~mm with BNB and 0.52~mm with BOA (one-sided paired Wilcoxon test, $p<10^{-8}$), and these two strategies found the best solution of any strategy in 90\% and 79\% of the cases, compared with 49\% for the local solver.
Fig.~\ref{fig_official_6} shows two BOA examples on \textit{ex vivo} tissue.

As the targets were centered near the starting palpation center, the local solver already performed well in most cases, and the global stage helped mainly in the hard ones. In the third of cases where the local solver did worst, BNB and BOA lowered the error in 84\% and 80\% of the cases, by 0.09 and 0.07~mm on average.
This improvement did not come from running the local solver more often. A random multi-start with as many runs as BOA was not more accurate than the local solver (0.56~mm, better in 63 and worse in 70 cases), whereas BNB and BOA each outperformed it in 108 of the 135 cases.
Thus, the improvement comes from where the global stage places the centers to search.

\begin{figure}[t]
  \centering
  \includegraphics[width=\columnwidth]{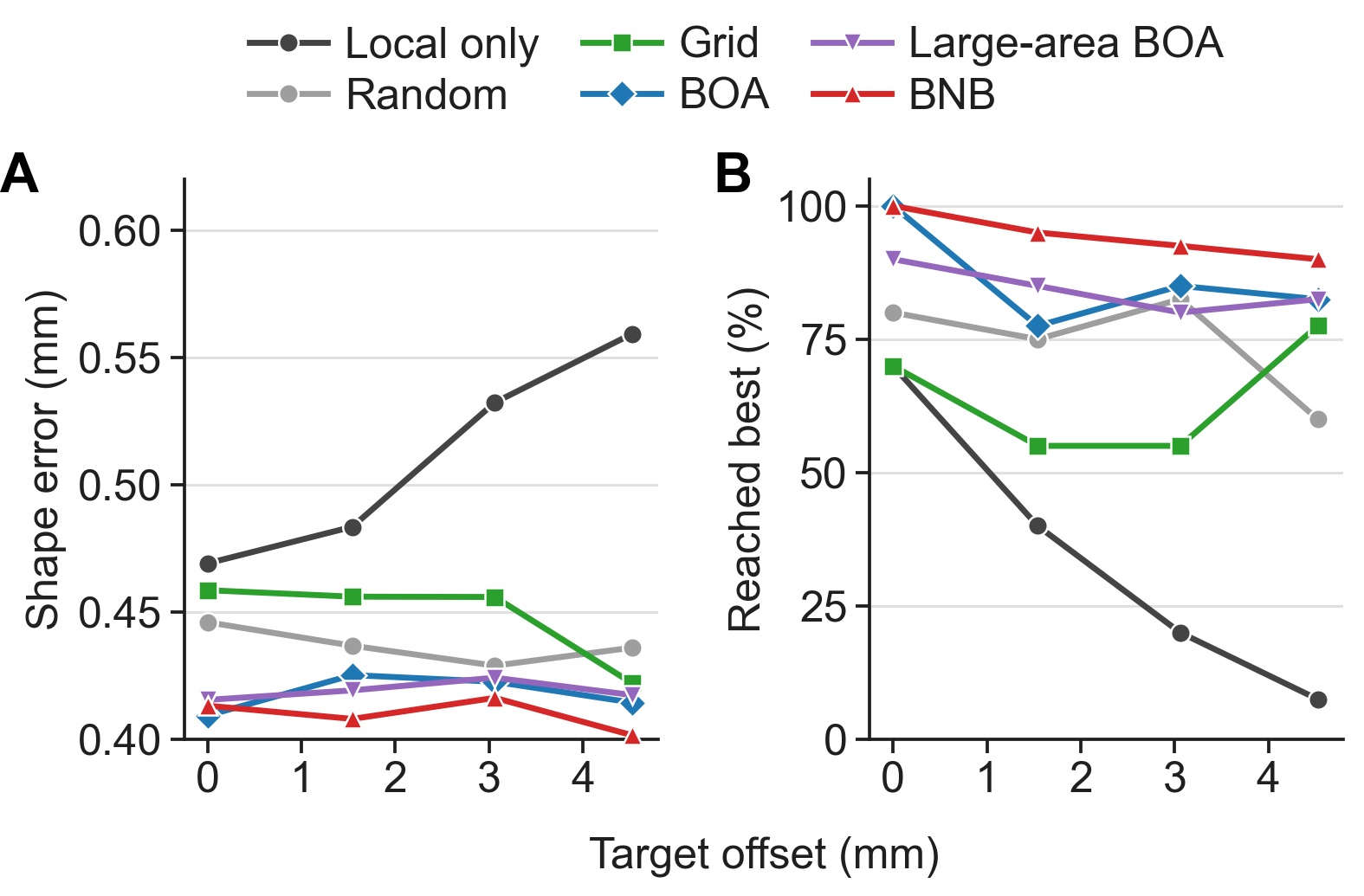}
  \caption{
  \textbf{Global-to-local planning for target shapes away from the initial palpation center (far-target study, Exp-3C): shape error and share of best solutions versus target offset.}
 Gaussian targets (middle and high amplitude) centered at 0, 1/4, 1/2 and 3/4 of the tissue half-width from the initial center in four directions (130 targets over the five learned models). 
 Target offset: mean distance of the target center from the initial palpation center (0, 1.5, 3.1 and 4.5~mm). 
 (A)~Shape error (lowest error achieved), mean over the targets. 
 (B)~Share of targets for which a strategy reached the best solution of any strategy (within 0.05~mm).
 Grid: $3\times3$ grid of candidate centers; Large-area BOA: Bayesian optimization over the bounding box extended by 2~mm, candidates projected onto the surface.
 }
 \label{fig:far_target}
\end{figure}

The choice of centers matters more when the target lies farther from the starting palpation center, because the local solver then starts far from the solution.
To test this, Gaussian targets were placed up to 4.5~mm from the starting center (130 targets, Fig.~\ref{fig:far_target}).
With increasing distance, the error of the local solver rose from 0.47 to 0.56~mm, whereas all global strategies stayed between 0.40 and 0.46~mm (BNB 0.40--0.42~mm).
BNB and BOA again found the best solution most often (93\% and 83\% of the targets, compared with 26\% for the local solver).

\subsubsection{Local and global-to-local planning towards real OCT datasets \textbf{(Exp-3D)}} 

To test the planner on real shapes, the targets were the OCT-measured post-deformed surfaces of the test measurements (occluded region excluded, 20 poses at four depths per tissue), for which the commanded palpation vector is known (Table~\ref{tab:measured}b).
With the palpation center at the contact point, the local solver recovered the commanded vector to 0.21 and 0.23~mm (direction error 2.6$^\circ$ and 3.1$^\circ$) on the soft and middle phantoms, and the planned surface matched the measurement as closely as the surface predicted from the true vector.
On the hard phantom and \textit{ex vivo} tissue, the vector error was larger (0.63--1.94~mm, on chicken tissue 1.65~mm averaged over three training seeds), although the planned surface fitted the measurement even better than the true vector did.
When the deformation is small or the labels are noisy, several palpation vectors explain the measured shape almost equally well, and measured targets cannot separate this ambiguity from model error.

Two further tests examined the robustness of the plans.
First, when the targets were generated by the models of the other two training seeds, the full-surface error increased only moderately on the phantoms (0.10--0.18 to 0.16--0.23~mm) but more on \textit{ex vivo} tissue (porcine 0.15 to 0.28~mm, chicken 0.37 to 0.80~mm).
Second, with the start 3.3~mm from the true contact point, BOA reduced the surface error of the local solver from 0.95 and 0.98 to 0.62 and 0.68~mm on the soft and middle phantoms (true configuration 0.35 and 0.38~mm) and improved the plan in 96 of the 100 cases on the five tissues.
Table~\ref{tab:inverse_summary} summarizes the inverse experiments. With known correspondence and a start near the contact point, the local solver suffices, whereas a distant start or unknown correspondence requires the global stage.

\begin{table}[t]
\centering
\caption{Inverse experiments: (a) local solver versus G2L, (b) planning toward measured OCT shapes (Exp-3D, 80 test cases per tissue)}
\label{tab:inverse_summary}\label{tab:measured}
\scriptsize
\setlength{\tabcolsep}{2.0pt}
\textbf{(a)}\par\vspace{1pt}
\begin{tabular}{@{}>{\raggedright\arraybackslash}p{1.75cm}>{\raggedright\arraybackslash}p{0.95cm}>{\raggedright\arraybackslash}p{1.05cm}>{\raggedright\arraybackslash}p{1.95cm}>{\raggedright\arraybackslash}p{2.05cm}@{}}
\toprule
\textbf{Experiment} & \textbf{Corresp.} & \textbf{Start} & \textbf{Local only} & \textbf{G2L} \\
\midrule
Exp-3A/3B, MLP targets & known & contact point & recovered & not needed \\
Exp-3D, measured shapes & known & contact point & 0.21--0.23~mm & not needed \\
Exp-3D, unknown contact & known & 3.3~mm off & 0.95--0.98~mm & \textbf{0.62--0.68}~mm (BOA) \\
Exp-3C, near center & unknown & nominal & 0.57~mm (49\%) & \textbf{0.51~mm (90\%)} (BNB) \\
Far targets & unknown & 0--4.5~mm off & 0.47--0.56~mm (70--8\%) & \textbf{0.40--0.42~mm (90--100\%)} (BNB) \\
\bottomrule
\end{tabular}
\par\vspace{4pt}\setlength{\tabcolsep}{3.0pt}
\textbf{(b)}\par\vspace{1pt}
\begin{tabular}{@{}lcccc@{}}
\toprule
& \multicolumn{2}{c}{\textbf{Palpation-vector error}} & \textbf{Direction} & \textbf{Surface RMS (mm)} \\
\cmidrule(lr){2-3}\cmidrule(lr){5-5}
\textbf{Tissue} & mean (mm) & median (mm) & error ($^\circ$) & plan / true vector \\
\midrule
Ph.\ soft   & 0.21 & 0.16 & 2.6 & 0.247 / 0.247 \\
Ph.\ middle & 0.23 & 0.17 & 3.1 & 0.248 / 0.247 \\
Ph.\ hard   & 0.63 & 0.64 & 6.0 & 0.149 / 0.164 \\
Chicken     & 1.94 & 1.31 & 16.8 & 0.410 / 0.479 \\
Porcine     & 0.89 & 0.77 & 11.7 & 0.356 / 0.386 \\
\bottomrule
\end{tabular}
\tablenote{\textit{Note:} (a)~Metrics differ between rows. Exp-3A/3B: full-surface error $<0.1$~mm in 2,225 of 3,240 cases. Exp-3D, measured shapes: palpation-vector error, soft and middle phantoms. Exp-3D, unknown contact: surface RMS to the measured shape, soft and middle phantoms (true vector 0.35--0.38~mm), BOA improved 96 of 100 plans. Exp-3C and far targets: mean shape error and share of cases reaching the best solution of any strategy, far targets up to 3/4 of the half-width from the center.
(b)~Targets: measured surfaces of the test poses (1.6--6.4~mm penetration). Ground truth: commanded palpation vector. Pal-3DOF local solver from the contact point. Surface RMS of the planned and the true-vector surface to the measurement. \textit{Ex vivo} vector errors vary by up to 0.08~mm with floating-point rounding (weak depth constraint).}
\end{table}

\section{Discussion}
\label{sec:discussion}

\subsection{Forward Model}
Based on the results in Section~\ref{sec:fp_results}, the forward model predicted the post-deformed surface of the phantoms accurately, with an error of 0.13--0.14~mm compared with 0.28~mm for a fitted elastic model (0.10 versus 0.15~mm on the hard phantom).
However, it was less accurate on \textit{ex vivo} tissue than on the phantoms, mainly because real tissue is inhomogeneous and responds differently to the same palpation at different locations.
The models fitted their training locations equally well (0.15 and 0.16~mm for chicken and porcine), but at new locations the error rose to 0.34 and 0.26~mm, although both tissues had similar label noise and amounts of data.
A second error source, drift and remaining dents of the \textit{ex vivo} surface between trajectories, was largely removed by rescanning the reference surface before each trajectory, which lowered the label magnitude at zero commanded penetration from 0.38 and 0.46 to 0.11--0.12~mm and the forward error from 0.43 and 0.47 to 0.34 and 0.26~mm.
Thus, the remaining \textit{ex vivo} error comes mainly from tissue inhomogeneity rather than from the measurement setup.

On the phantoms, the learned model outperformed a fitted elastic model, and on \textit{ex vivo} tissue the two were about equally accurate at new locations, with the learned model better near the palpation axis.
Neither regularization nor a physics prior improved the learned model on \textit{ex vivo} tissue.
Thus, learning the deformation from OCT observations without a physical model was more accurate than a fitted elastic model on the phantoms and comparable on \textit{ex vivo} tissue, and on the softer phantoms it was accurate enough to plan palpations toward measured shapes (Exp-3D).
In addition, we used the elastic half-space model as a physics reference rather than a calibrated finite element model.
A finite element model would require identifying the material and contact parameters of each tissue and is much slower to evaluate, whereas the learned model needs neither and is evaluated in milliseconds, which suits gradient-based planning.
Overall, the learned model is fast and needs no tissue parameters, but its accuracy on \textit{ex vivo} tissue is limited by the inhomogeneity of real tissue.

\subsection{Global-to-Local (G2L) Inverse Planner}
In Exp-3A and Exp-3B, the local solver recovered the target when it optimized all three palpation-vector components, the correspondence was known and it started near the contact point, and with the center at the contact point the remaining fit error was the sampling floor rather than a local minimum, except for some starts on chicken tissue.
When the correspondence is unknown, however, the local solver depends on the initial palpation center, and the global stage reduces this dependence.
BNB and BOA reached the best solution in most cases, and all global strategies kept the shape error between 0.40 and 0.46~mm for targets away from the initial center.
Near the initial center, random multi-start did not improve on the local solver, so the benefit comes from where the global stage samples.

However, G2L is not always the most accurate planner when compared with a gradient-free search over all planning variables.
As the learned model evaluates a full surface in milliseconds, a gradient-free differential-evolution search over all five planning variables (about 1950 model evaluations per case) reached lower errors on the same targets, and on the far targets also in less time.
With the budget of BOA (300 evaluations), however, it was less accurate than BOA on the far targets and about as accurate in Exp-3C.
G2L is thus preferable when model evaluations are limited, e.g., for slower models or larger surfaces, and BOA suits this case best, as it needs about a quarter of the local refinements of BNB (10 versus 38) for a similar error (0.52 versus 0.51~mm).
In addition, G2L separates the search over the contact point, where wrong correspondences and a poor start make the local solver fail, from an accurate gradient refinement of the palpation vector, and its search map shows where on the surface a palpation can produce the target shape.

For measured target shapes (Exp-3D), the palpation was identifiable from the shape when the deformation was large relative to the label noise (soft and middle phantoms), and only partly identifiable otherwise.
When the targets were generated with the models of the other training seeds, the error of the planned surface increased by 0.05--0.07~mm on the phantoms, by 0.13~mm on porcine and by 0.42~mm on chicken tissue.
The chicken tissue was the most sensitive because its model generalized least to new locations and its shape constrained the depth of the palpation vector only weakly.
Thus, the planned palpation for a target shape is reliable when the deformation is large relative to the label noise and the model can generalize to new locations.

\subsection{Limitations and Future Work}
As a first evaluation, our experiments were conducted under controlled laboratory conditions (rather than in clinical settings).
We discuss the limitations of this study in five areas associated with the corresponding future work.

\subsubsection{Calibration and kinematics}
The tooltip error of about 1.1~mm in the kinematics verification was mostly a constant offset, which may stem from the OCT-to-robot calibration, the tooltip offset or the tip measurement.
The error was similar at the three heights (mean 1.05--1.08~mm, Table~\ref{exp_kinematics}), which indicates a systematic offset rather than an error that grows with depth.
In future work, we will re-estimate the OCT-to-robot calibration and the OCT lateral scale jointly to reduce this end-to-end system error.

\subsubsection{Testing dataset}
The \textit{ex vivo} tests covered only chicken and porcine tissue, which may not represent the variability of clinical tissue such as human skin.
Moreover, the trajectories of one palpation center were acquired consecutively at the same site.
The per-trajectory reference removes the resulting drift and dents from the labels but not a possible change of the tissue response after repeated palpation.
In addition, each tissue-specific model was trained and tested on data from one session.
To handle the variability between specimens and sessions, we will develop faster OCT scanning patterns that cover a large region in less time and models that adapt from the small amount of data that can be collected intraoperatively.

\subsubsection{Tooltip occlusion}
The tooltip occludes the tissue beneath and around it, so this region, where the deformation is largest, was excluded from the labels.
The model therefore interpolates the deformation there, which may limit the accuracy of the predicted surface near the contact point.
In future work, a second scanner viewing from another direction could provide labels in this region.

\subsubsection{Point-wise model}
The model predicts each point's displacement independently from its position relative to the contact point, so it does not use information from neighboring points.
As a result, the predicted surface is not constrained to be smooth between points, and the model cannot use the local surface shape to account for differences between tissue locations.
This design keeps the model small and fast to evaluate, which suits gradient-based planning.
In future work, we will explore graph and point-cloud networks over neighboring points \cite{li2024graph, qi2017pointnet}, which encode the local surface geometry but are computationally more costly.
More efficient variants of these architectures may reduce this cost and keep the model fast enough for planning.

\subsubsection{Robot deployment for clinical translation}
In this work, the palpation configurations for the target shapes were computed in the learned model and evaluated on phantoms and \textit{ex vivo} tissue only.
Clinical use requires validation on \textit{in vivo} tissue, which differs in perfusion, temperature and physiological motion and may therefore respond differently to palpation.
We will develop an improved framework on human skin, which requires faster OCT scanning, compensation of tissue motion and a medical tool that is safe for skin contact.

\section{Conclusion}

In this work, we presented OCT-DeformNet, a data-driven model that predicts the OCT-observed surface deformation of soft tissue under robotic palpation from the palpation vector and the pre-deformed OCT surface.
The model is learned from OCT observations, without a prior physical model, tissue material parameters or the tool geometry as input, and is supported by a calibrated robot--OCT data acquisition with artifact-aware labels and a global-to-local inverse planner.
On the phantoms, the model predicted unseen palpation orientations with errors of 0.10--0.14~mm, below those of a fitted elastic model, and on \textit{ex vivo} tissue it predicted unseen locations with errors of 0.26--0.34~mm, about as accurate as a fitted elastic model.
With these models, the global-to-local planner found better palpation configurations than local optimization, in particular for targets away from the initial palpation center, and from measured OCT shapes of the softer phantoms it recovered the commanded palpation to about 0.2~mm.
On \textit{ex vivo} tissue, however, the palpation vector was only partly identifiable from the measured shape.
These results show that a model learned from OCT observations can be accurate enough to plan palpations toward measured shapes on the softer phantoms.

Beyond prediction, the learned model can serve as a fast, differentiable simulator for robot motion planning.
The global-to-local planner uses this property in two stages.
The global stage searches over the contact point and produces a search map that shows where on the surface a palpation can produce the target shape, and the local stage refines the palpation vector with gradients through the model.
This separation makes the planner less sensitive than the local solver to a poor start and to unknown point correspondence, and it needs only a few model evaluations, so it can also be used with slower and more expressive models.
When the planned palpations are executed and verified on real tissue, these models could let robots plan tool--tissue interactions directly at the level of tissue shape. 
This opens a path toward shape-guided robotic microsurgery and OCT-guided interventions in which the desired deformation, rather than the tool motion, is specified.
In future work, we will test the framework with \textit{in vivo} tissue and integrate it into intraoperative OCT systems, toward clinical translation to procedures such as ophthalmic and dermatologic surgery.

\clearpage
\onecolumn
\appendices
\renewcommand{\topfraction}{0.95}\renewcommand{\dbltopfraction}{0.95}\renewcommand{\textfraction}{0.05}
\renewcommand{\floatpagefraction}{0.85}\renewcommand{\dblfloatpagefraction}{0.85}
\section{Implementation Details}
\subsection{MLP Architecture and Modeling Pipeline}

The MLP maps the concatenated palpation vector and center-to-point vector to the displacement of the point.
The layer sizes, including those of the ablation models, are set in a configuration file.

The models are trained with a supervised learning pipeline in PyTorch, using the Adam optimizer with a weight decay of $1\times10^{-4}$ and {the mean Euclidean-distance loss of Eq.~\eqref{eq:mse_loss} (the distance-scaled weighting available in the code is set to unit weights). The ablation models of Table~\ref{fp_ablation_phase_I} use the coordinate MSE with input standardization}.
Random seeds are fixed for NumPy and PyTorch.

{The deployed models use a random sample-level 70\%/30\% training/validation split (samples of the same palpation configuration can fall in both sets), whereas the ablation models of Table~\ref{fp_ablation_phase_I} use a grouped 60/20/20\% training/validation/test split by palpation configuration.} Training uses mini-batches and is monitored by the RMSE, mean and maximum point error. 

{The deployed models use the input features (palpation vector and center-to-point vector) in millimeters without further scaling. The ablation models of Table~\ref{fp_ablation_phase_I} standardize each input feature with the mean and standard deviation of the training samples, $x_{\text{norm}} = (x - \mu_{\text{train}})/s_{\text{train}}$.}

\subsection{Bayesian Optimization Algorithm (BOA) Framework}
BOA models the fit error $f(\mathbf{x})$ over the palpation center $\mathbf{x}$ with Gaussian-process regression,
\begin{equation}
f(\mathbf{x}) \sim \mathcal{GP}\left(m(\mathbf{x}), k(\mathbf{x}, \mathbf{x}')\right)
\end{equation}
with mean $m$ and kernel $k$. For the evaluated centers $X$ with errors $\mathbf{y}$, the posterior mean and variance at a query $\mathbf{x}^*$ are
\begin{align}
\mu(\mathbf{x}^*) &= m + K(\mathbf{x}^*, X) \big(K(X, X) + \sigma_n^2 I\big)^{-1} (\mathbf{y} - m) \\
\sigma^2(\mathbf{x}^*) &= k(\mathbf{x}^*, \mathbf{x}^*) \nonumber \\ &\quad - K(\mathbf{x}^*, X) \big(K(X, X) + \sigma_n^2 I\big)^{-1} K(X, \mathbf{x}^*)
\end{align}
where $K(\cdot, \cdot)$ represents the kernel covariance matrices evaluated between the respective training and test inputs{, $k$ is a constant-scaled Mat\'ern kernel ($\nu = 5/2$), $m$ the mean of the observed errors and $\sigma_n^2$ a fitted noise variance (scikit-optimize defaults)}. 

The next center minimizes an acquisition function. {The lower confidence bound ($\alpha_{\text{LCB}}$, minimized) prioritizes regions with a low predicted error or high uncertainty:}
\begin{equation}
\alpha_{\text{LCB}}(\mathbf{x}) = \mu(\mathbf{x}) - \kappa \sigma(\mathbf{x})
\end{equation}
where $\kappa > 0$ {($\kappa = 1.96$)} is a tuning parameter controlling the exploration-exploitation trade-off.
Alternatively, the expected improvement ($\alpha_{\text{EI}}$) {rewards an expected reduction below the best observed error $f^* = \min_n y_n$:}
\begin{equation}
\alpha_{\text{EI}}(\mathbf{x}) = \mathbb{E}\left[\max\left(0, f^* - f(\mathbf{x})\right)\right]
\end{equation}

{The global search used the LCB acquisition (scikit-optimize, 10 evaluations including 5 random initial points).}

\subsection{{Center-Sampled Quadtree Subdivision (BNB) for Global Search}}

{To reduce the risk of local minima of the 5-DOF inverse problem, a global search over the 2-D palpation center $(x, y)$ on the pre-deformed surface minimizes the fit error $E(\cdot)$, the RMS nearest-neighbor distance between the predicted and the target surface after local refinement.}

{The 2-D region $Q_{\text{init}}$ is recursively divided into quadrants.} 

\begin{enumerate}
    \item \textbf{Global Search via Palpation Center Initialization:} 
    Each sub-region $Q \subseteq Q_{\text{init}}$ is represented by a candidate center $\mathbf{c}_i$. {The constrained trust-region local solver (SciPy trust-constr, Algorithm~\ref{generalized_algorithm_1}) is initialized from this center (moved to the nearest surface point) to refine the palpation configuration} and compute a locally optimal error value $E_{\text{local}}(\mathbf{c}_i)$.

    \item \textbf{Branch Pruning via Error Evaluation:} 
    {The framework keeps the best error $E_{\text{best}}$ found so far. Each sub-region $Q$ is evaluated at its center $\mathbf{c}_Q$ (local refinement started there). A region is subdivided into four children only if $\min\big(E(\mathbf{c}_Q), E(\mathbf{c}_{\text{parent}})\big) \le E_{\text{best}}$, and otherwise pruned, for subdivision levels 0--3 (at most 85 evaluations). Because $E(\mathbf{c}_Q)$ is a sample rather than a lower bound, this center-sampled subdivision is a heuristic and does not guarantee the global optimum.}
\end{enumerate}

\subsection{Differential-Evolution Reference Planner}
\label{sec:app_de}
The gradient-free reference planner of Exp-3C optimizes the five planning variables with the differential evolution of SciPy (75 candidates per generation, budget of 2000 model evaluations, no gradient-based polishing, fixed seed).
The variables are the palpation center $(c_x, c_y)$ within the bounding box of the pre-deformed surface (moved to the nearest surface point, like the G2L candidates) and the palpation vector $\Delta v$.
The planner constraints ($\|\Delta v\|_2 \le 8$~mm, $\Delta v_z \le 0$, cone half-angle $25^\circ$) enter as penalties.
The objective is the mean nearest-neighbor distance from all target points to the predicted surface, which is close to the fit error $E(\cdot)$ computed at the reference points.
It used the same targets, models and shape-error metric as the G2L strategies.
For the comparison at equal budget, it was rerun with 300 and 1100 model evaluations, about those of BOA and BNB. It was also run with five random seeds at budgets of 300 and 2000 (the mean shape error changed by at most 0.04~mm at 300 and 0.002~mm at 2000 evaluations).

\subsection{Summary of the Data Collection}\label{sec:app_data}
\begin{figure*}[!t] 
\centering
\includegraphics[width=\textwidth]{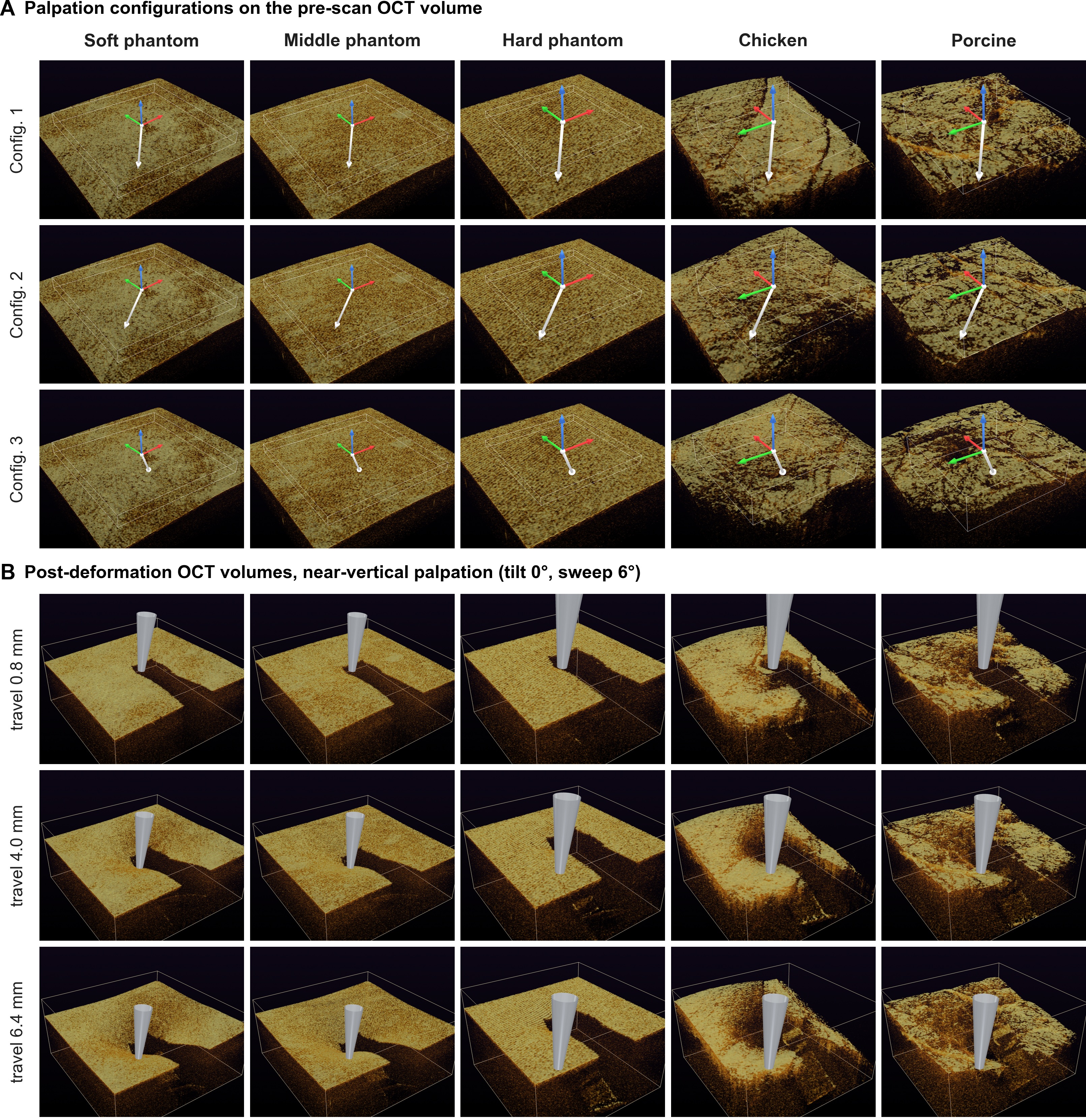}
\caption{\textbf{Tissue configurations and OCT volumes of the five specimens.} (A)~Three recorded palpation configurations (tilt/sweep $0^\circ/6^\circ$, $-12^\circ/18^\circ$, $-24^\circ/-30^\circ$) on the tool-free pre-scan OCT volume: region of interest (white box), local frame at the palpation center ($x$, $y$, $z$: red, green, blue) and palpation vector $\Delta\mathbf{v}$ (white arrow, to the commanded tooltip position at 6.4~mm penetration). Phantoms: one site; chicken and porcine: one site per configuration, labeled with each trajectory's own pre-scan (Section~\ref{sec:exv_reference}). (B)~Raw post-deformation OCT volumes of the near-vertical palpation (tilt $0^\circ$, sweep $6^\circ$) at 0.8, 4.0 and 6.4~mm penetration, with the tooltip CAD model at its commanded pose (dark region next to the tool: its OCT shadow). Crops: $21\times21$~mm (soft and middle phantoms), $15\times15$~mm (others); all volumes: palpation scan setting, lateral pixel pitch 106.7~$\mu$m, axial 13.4~$\mu$m.}
\label{fig:appendix_real_config} 
\end{figure*}

\begin{figure*}[!t] 
\centering
\includegraphics[width=0.90\textwidth]{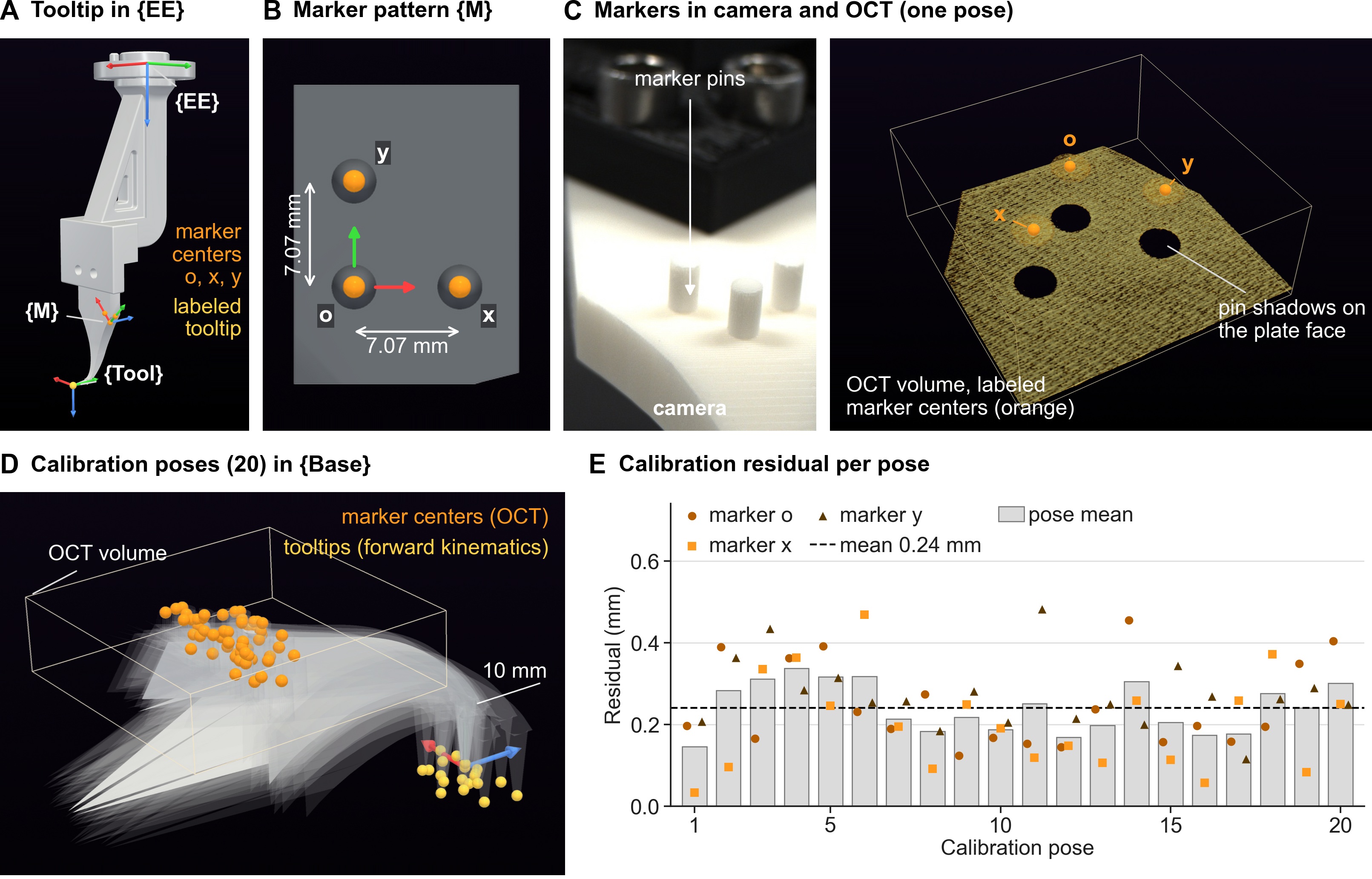}
\caption{\textbf{Calibration set-up.} (A)~Tooltip CAD model in $\{\mathrm{EE}\}$ with the labeled marker centers $o$, $x$, $y$ (orange), the labeled tooltip (gold) and the frames $\{\mathrm{EE}\}$, $\{\mathrm{M}\}$ and $\{\mathrm{Tool}\}$. (B)~Marker pattern $\{\mathrm{M}\}$ (markers 7.07~mm apart). (C)~Marker pins in the camera and in the raw OCT volume of one calibration pose (labeled centers, orange). (D)~The 20 robot poses of the separate calibration for the kinematics verification in $\{\mathrm{Base}\}$: tooltips by forward kinematics (gold), marker centers measured with OCT (orange) and the OCT volume outline. Scale bar 10~mm. (E)~Residual per pose between the OCT-measured and the predicted marker centers (in-sample mean 0.24~mm, leave-one-pose-out 0.26~mm). The calibration accuracy in Fig.~\ref{fig_official_2}C is computed from 42 training and 20 test poses (palpation scan setting).}
\label{fig:appendix_calib_config} 
\end{figure*}

Table~\ref{tab:data_collection_summary} summarizes the data collection, Fig.~\ref{fig:appendix_real_config} shows the recorded palpation configurations and raw OCT volumes, and Fig.~\ref{fig:appendix_calib_config} the calibration set-up.

\noindent\textbf{Pre-deformed reference for \textit{ex vivo} tissue.} Compared with the pre-scan taken before each trajectory (tooltip 1.6~mm above the contact point), the initial pre-scan of the specimen differed by a median of 0.19--0.35~mm (chicken) and 0.43--0.55~mm (porcine) near the palpation center, and on porcine tissue the difference increased with the acquisition order.
Each trajectory also left a dent of about 0.2~mm (median) near the contact point on porcine tissue (scan with the tooltip retracted 12~mm afterwards).
Points hidden by the tool in the per-trajectory pre-scan carry no label.
For the phantoms, the initial pre-scan was kept because their surface recovered between trajectories (13--53~$\mu$m).

\begin{table}[!htbp]
\centering
\caption{Summary of experimental data collection parameters}
\label{tab:data_collection_summary}
\small
\begin{tabularx}{\linewidth}{@{}lX@{}}
\toprule
\textbf{Parameter} & \textbf{Specifications / Experimental Values} \\ 
\midrule
Tissue \& Phantom Specimens & 
\begin{minipage}[t]{\linewidth}
\begin{itemize}
    \setlength{\itemsep}{1pt}
    \setlength{\parskip}{0pt}
    \setlength{\parsep}{0pt}
    \item {Phantom soft: Silicone 40A, 2.0~mm hollow layer}
    \item {Phantom middle: Silicone 40A, 6.0~mm hollow layer}
    \item {Phantom hard: Silicone 40A, no hollow layer}
    \item Chicken tissue
    \item Porcine tissue
\end{itemize}
\end{minipage} \\ \addlinespace
Reference Origin & Palpation center (origin of the local frame) \\ \midrule
Palpation Method & Stop-and-scan palpation trajectories \\ \midrule
Orientation Ranges & {Tilting $-24$ to $0^\circ$; sweeping $-30$ to $+30^\circ$} \\ \midrule
Penetration Depth & {0--8~mm commanded} \\
\bottomrule
\end{tabularx}
\end{table}

\begin{figure*}[t]
  \centering
  \includegraphics[width=\textwidth]{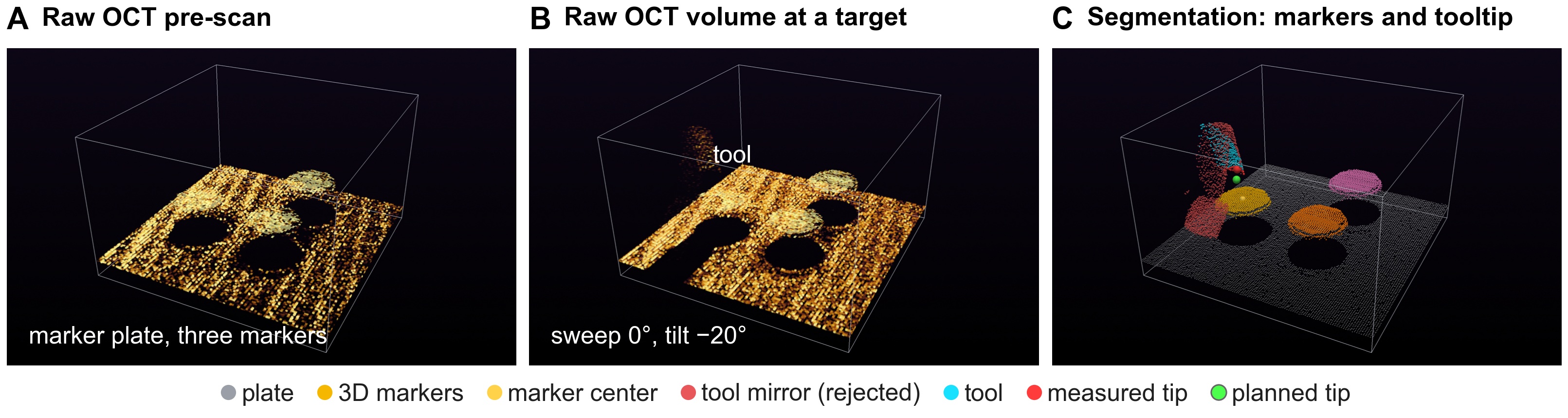}
  \caption{\textbf{Kinematics verification: OCT processing and tooltip segmentation.}
  One target of the kinematics test (planned offset 2.0~mm, low plate height, $512\times512$ scans), in the OCT frame and the bounding box of the cropped volume.
  (A)~Raw OCT pre-scan: marker plate with three cylindrical markers (center spacing 6.00~mm; noise floor transparent).
  (B)~Raw OCT volume at the target (sweep $0^\circ$, tilt $-20^\circ$), tool above the marker.
  (C)~Segmentation: markers detected in the pre-scan (one color each; gold sphere: fitted marker center) and plate (gray); tool points above the pre-scan surface, split into mirror images of the tool above the depth window, removed with the tooltip model at the commanded pose (red), and the kept tool points (cyan); measured tip (red sphere, mean of the tool points closest to the marker) and planned tip (green, 2.0~mm from the marker center along the tool $y$ axis).
  }
  \label{fig:appendix_kin_processing}
\end{figure*}

\section{Supplementary Results}
\begin{figure*}[!t] 
\centering
\includegraphics[width=1.0\textwidth]{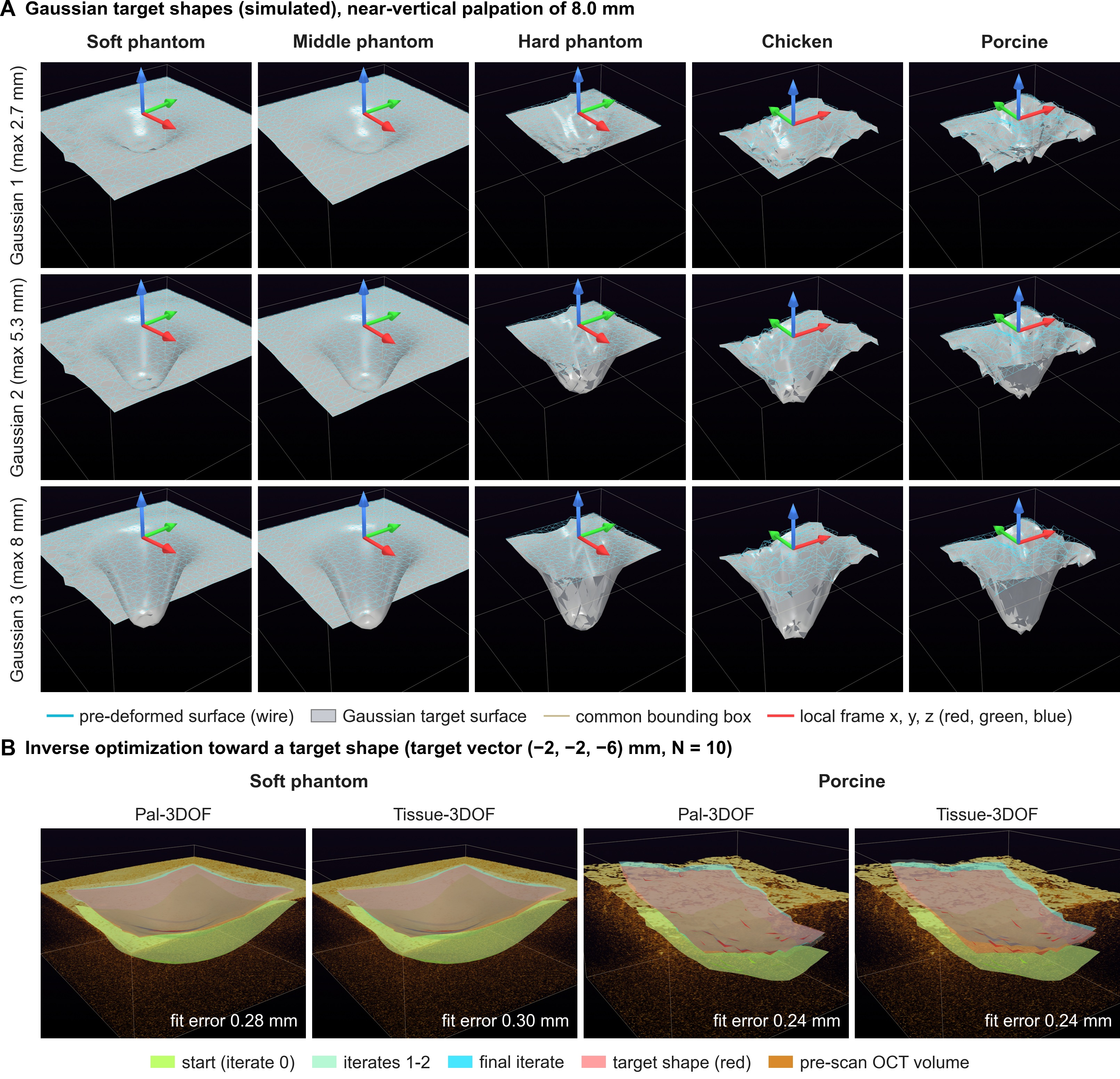}
\caption{\textbf{Gaussian target shapes and inverse optimization.} (A)~Simulated Gaussian target shapes for the five specimens (columns) and amplitude factors 1/3, 2/3 and 1 (rows): pre-deformed OCT surface (cyan wire) and target surface (light gray) for a near-vertical palpation of 8.0~mm. Common bounding box $15.9\times15.7\times9.5$~mm. (B)~Local solver ($N=10$) toward the MLP-predicted surface of the palpation vector $(-2,-2,-6)$~mm (red) for the soft phantom and porcine tissue, started from the palpation vector $(0,-4,-12)$~mm with an earlier solver version that updated all inputs (tile labels Pal-3DOF and Tissue-3DOF give the run mode): predicted surfaces at the start (lime), at the intermediate iterates (translucent) and at the final iterate (cyan) over the pre-scan OCT volume. Fit error at the final iterate in each tile.}
\label{fig:appendix_gp} 
\end{figure*}

This appendix gives further results of the forward and inverse experiments.
Fig.~\ref{fig:appendix_gp} shows the Gaussian target shapes of the controlled studies (Tables~\ref{fp_shape_generalization_test} and~\ref{fp_ablation_phase_I}) and local inverse solver runs toward a target shape.
Tables~\ref{ip_exp_generalized_test} and~\ref{ip_global_generalized_amp} give the inverse results, and Fig.~\ref{fig:appendix_kin_processing} the kinematics verification.

\begin{table}[!htbp]
\centering
\caption{Global-to-local planning with synthetic Gaussian targets: mean shape error per amplitude over nine target palpation vectors per cell (mm, best per row in bold)}
\label{ip_global_generalized_amp}
\scriptsize
\setlength{\tabcolsep}{3.0pt}
\begin{tabular}{@{}llccccc@{}}
\toprule
\textbf{Tissue} & \textbf{Target} & \textbf{Local} & \textbf{BNB} & \textbf{BOA} & \textbf{Grid} & \textbf{Random} \\
\midrule
\multirow{3}{*}{Ph.\ soft} & low & 0.397 & \textbf{0.349} & 0.353 & 0.360 & 0.393 \\
 & middle & 0.539 & \textbf{0.484} & 0.496 & 0.501 & 0.557 \\
 & high & 0.765 & \textbf{0.674} & 0.686 & 0.720 & 0.749 \\
\midrule
\multirow{3}{*}{Ph.\ middle} & low & \textbf{0.316} & 0.332 & 0.418 & 0.322 & 0.392 \\
 & middle & \textbf{0.494} & 0.516 & 0.544 & 0.500 & 0.594 \\
 & high & 0.713 & 0.726 & 0.753 & \textbf{0.710} & 0.778 \\
\midrule
\multirow{3}{*}{Ph.\ hard} & low & 0.363 & 0.343 & \textbf{0.336} & 0.372 & 0.406 \\
 & middle & 0.593 & 0.559 & \textbf{0.539} & 0.582 & 0.589 \\
 & high & 0.633 & 0.601 & \textbf{0.581} & 0.626 & 0.623 \\
\midrule
\multirow{3}{*}{Chicken} & low & 0.592 & 0.404 & \textbf{0.360} & 0.495 & 0.462 \\
 & middle & 0.643 & 0.566 & \textbf{0.564} & 0.637 & 0.596 \\
 & high & 0.734 & \textbf{0.572} & 0.642 & 0.704 & 0.656 \\
\midrule
\multirow{3}{*}{Porcine} & low & 0.431 & 0.391 & \textbf{0.388} & 0.418 & 0.403 \\
 & middle & 0.543 & 0.517 & \textbf{0.514} & 0.542 & 0.565 \\
 & high & 0.738 & 0.626 & \textbf{0.623} & 0.685 & 0.667 \\
\midrule
\multicolumn{2}{@{}l}{All (mean)} & 0.57 & \textbf{0.51} & 0.52 & 0.55 & 0.56 \\
\multicolumn{2}{@{}l}{Best found (\%)} & 49 & \textbf{90} & 79 & 59 & 41 \\
\bottomrule
\end{tabular}
\tablenote{\textit{Note:} Error: mean nearest-neighbor distance from the target points to the predicted surface, evaluated on a 0.075-mm grid of the pre-deformed surface (sampling floor 0.03~mm). Lowest error achieved by the local refinements of each strategy. Target: Gaussian target low, middle, high (amplitude 1.5, 3.0, 4.5~mm; $\sigma$ 0.75, 1.5, 2.25~mm). Target palpation vectors: $(x,y)\in\{(-0.1,-0.1),(1.5,-1.5),(-1.5,1.5)\}$~mm, $z\in\{-6,-4.5,-3\}$~mm. SD over the nine targets 0.006--0.093~mm. Local refinements per case: BNB 38, BOA 10, Grid 9, Random 10 (mean). Best found: share of the 135 cases within 0.05~mm of the best error of any strategy.}
\end{table}

\begin{table}[!htbp]
\centering
\caption{Forward prediction error on synthetic Gaussian targets and real-tissue test data (mm, mean $\pm$ SD over three seeds)}
\label{fp_shape_generalization_test}
\scriptsize
\setlength{\tabcolsep}{2.2pt}
\begin{tabular}{@{}llccc>{\columncolor{gray!15}}c@{}}
\toprule
& & \multicolumn{3}{c}{\textbf{Synthetic Gaussian targets}} & \multicolumn{1}{c}{\cellcolor{gray!15}\textbf{Measured OCT}} \\
\cmidrule(lr){3-5} \cmidrule(l){6-6}
& \textbf{Tissue} & \textbf{One} & \textbf{Two} & \textbf{Three} & \textbf{Real (test)} \\
\midrule
\multirow{5}{*}{\rotatebox{90}{MAE}}
& Ph.\ soft   & $0.014 \pm 0.000$ & $0.020 \pm 0.000$ & $0.024 \pm 0.001$ & $0.142 \pm 0.007$ \\
& Ph.\ middle & $0.014 \pm 0.000$ & $0.021 \pm 0.001$ & $0.029 \pm 0.002$ & $0.129 \pm 0.002$ \\
& Ph.\ hard   & $0.029 \pm 0.002$ & $0.038 \pm 0.005$ & $0.055 \pm 0.003$ & $0.099 \pm 0.001$ \\
& Chicken     & $0.026 \pm 0.002$ & $0.038 \pm 0.006$ & $0.052 \pm 0.003$ & $0.344 \pm 0.012$ \\
& Porcine     & $0.028 \pm 0.001$ & $0.040 \pm 0.006$ & $0.049 \pm 0.005$ & $0.263 \pm 0.002$ \\
\midrule
\multirow{5}{*}{\rotatebox{90}{RMSE}}
& Ph.\ soft   & $0.032 \pm 0.001$ & $0.050 \pm 0.001$ & $0.062 \pm 0.004$ & $0.251 \pm 0.005$ \\
& Ph.\ middle & $0.032 \pm 0.001$ & $0.051 \pm 0.004$ & $0.071 \pm 0.005$ & $0.250 \pm 0.005$ \\
& Ph.\ hard   & $0.046 \pm 0.003$ & $0.057 \pm 0.009$ & $0.083 \pm 0.003$ & $0.168 \pm 0.003$ \\
& Chicken     & $0.041 \pm 0.004$ & $0.062 \pm 0.009$ & $0.082 \pm 0.007$ & $0.470 \pm 0.021$ \\
& Porcine     & $0.045 \pm 0.001$ & $0.063 \pm 0.012$ & $0.071 \pm 0.008$ & $0.366 \pm 0.002$ \\
\bottomrule
\end{tabular}
\tablenote{\textit{Note:} Gaussian: test set of palpation configurations (grouped split, standardized inputs, best-validation checkpoint, the training procedure of Table~\ref{fp_ablation_phase_I}, whose four-layer P+T runs are Gaussian Three).
Real (shaded): measured test data with tool orientations (phantoms) or locations (\textit{ex vivo}) different from the training ones. Labels contain only observed points (Section~\ref{sec:label_occlusion}).
The model used in the inverse studies is that of the first seed (MAE 0.140, 0.131, 0.099, 0.334, 0.261~mm in the order of the rows).
Reference baselines on the real data (MAE, mm): zero displacement 0.90, 0.99, 0.30, 0.48, 0.41, and mean training displacement for the commanded penetration depth 0.54, 0.56, 0.16, 0.39, 0.30.}
\end{table}

\begin{table}[!htbp]
\centering
\caption{Ablation of MLP inputs and depth (RMSE in mm, mean $\pm$ SD over three seeds, test palpation configurations)}
\label{fp_ablation_phase_I}
\scriptsize
\setlength{\tabcolsep}{1.6pt}
\begin{tabular}{@{}llcccc@{}}
\toprule
\textbf{Tissue} & \textbf{Input} & \textbf{1 layer} & \textbf{2 layers} & \textbf{3 layers} & \textbf{4 layers} \\
\midrule
\multirow{3}{*}{Ph.\ soft} & P & $0.919 \pm 0.000$ & $0.920 \pm 0.000$ & $0.920 \pm 0.000$ & $0.920 \pm 0.000$ \\
 & T & $0.828 \pm 0.004$ & $0.830 \pm 0.004$ & $0.833 \pm 0.002$ & $0.831 \pm 0.002$ \\
\rowcolor{gray!15} & P+T & $0.149 \pm 0.008$ & $0.066 \pm 0.001$ & $0.058 \pm 0.009$ & $0.062 \pm 0.004$ \\
\midrule
\multirow{3}{*}{Ph.\ middle} & P & $0.965 \pm 0.000$ & $0.966 \pm 0.000$ & $0.967 \pm 0.000$ & $0.967 \pm 0.000$ \\
 & T & $0.879 \pm 0.004$ & $0.882 \pm 0.003$ & $0.880 \pm 0.005$ & $0.881 \pm 0.005$ \\
\rowcolor{gray!15} & P+T & $0.176 \pm 0.002$ & $0.071 \pm 0.003$ & $0.070 \pm 0.002$ & $0.071 \pm 0.005$ \\
\midrule
\multirow{3}{*}{Ph.\ hard} & P & $1.325 \pm 0.000$ & $1.327 \pm 0.000$ & $1.330 \pm 0.001$ & $1.329 \pm 0.001$ \\
 & T & $1.557 \pm 0.003$ & $1.560 \pm 0.007$ & $1.560 \pm 0.003$ & $1.558 \pm 0.005$ \\
\rowcolor{gray!15} & P+T & $0.331 \pm 0.004$ & $0.083 \pm 0.013$ & $0.072 \pm 0.008$ & $0.083 \pm 0.003$ \\
\midrule
\multirow{3}{*}{Chicken} & P & $1.270 \pm 0.000$ & $1.271 \pm 0.001$ & $1.273 \pm 0.000$ & $1.273 \pm 0.000$ \\
 & T & $1.440 \pm 0.003$ & $1.442 \pm 0.002$ & $1.445 \pm 0.002$ & $1.440 \pm 0.006$ \\
\rowcolor{gray!15} & P+T & $0.335 \pm 0.029$ & $0.073 \pm 0.009$ & $0.062 \pm 0.011$ & $0.082 \pm 0.007$ \\
\midrule
\multirow{3}{*}{Porcine} & P & $1.259 \pm 0.000$ & $1.261 \pm 0.001$ & $1.263 \pm 0.001$ & $1.263 \pm 0.000$ \\
 & T & $1.472 \pm 0.001$ & $1.469 \pm 0.007$ & $1.472 \pm 0.006$ & $1.466 \pm 0.005$ \\
\rowcolor{gray!15} & P+T & $0.305 \pm 0.009$ & $0.077 \pm 0.006$ & $0.071 \pm 0.011$ & $0.071 \pm 0.008$ \\
\bottomrule
\end{tabular}
\tablenote{\textit{Note:} P: palpation vector; T: center-to-point vector; P+T: both (proposed). Gaussian Three labels (amplitude factor 1) on the five tissue surfaces; seeds 42--44; grouped 60/20/20\% split by palpation configuration; inputs standardized with training statistics; Adam, coordinate MSE, at most 60 epochs, best-validation checkpoint. Hidden widths [64], [128,64], [128,128,64] and [128,128,64,32].}
\end{table}

\begin{table*}[!t]
\centering
\caption{Local inverse solver with MLP-predicted target shapes: fit error at the $N\times N$ reference points and error over the full surface at the final iterate (RMSE over 27 target palpation vectors, mm)}
\label{ip_exp_generalized_test}
\renewcommand{\arraystretch}{1.1}
\setlength{\tabcolsep}{3.8pt}
\resizebox{\textwidth}{!}{%
\begin{tabular}{@{}ll cccccccc cccccccc@{}}
\toprule
& & \multicolumn{2}{c}{\textbf{Pal-x}} & \multicolumn{2}{c}{\textbf{Pal-y}} & \multicolumn{2}{c}{\textbf{Pal-z}} & \multicolumn{2}{c}{\textbf{Pal-3DOF}} & \multicolumn{2}{c}{\textbf{Tissue-x}} & \multicolumn{2}{c}{\textbf{Tissue-y}} & \multicolumn{2}{c}{\textbf{Tissue-z}} & \multicolumn{2}{c}{\textbf{Tissue-3DOF}} \\
\cmidrule(lr){3-4} \cmidrule(lr){5-6} \cmidrule(lr){7-8} \cmidrule(lr){9-10} \cmidrule(lr){11-12} \cmidrule(lr){13-14} \cmidrule(lr){15-16} \cmidrule(lr){17-18}
\textbf{Model} & \textbf{Points} & Fit & Surf. & Fit & Surf. & Fit & Surf. & Fit & Surf. & Fit & Surf. & Fit & Surf. & Fit & Surf. & Fit & Surf. \\
\midrule\multirow{3}{*}{Phantom soft} & N = 1 & 0.428 & 0.315 & 0.564 & 0.428 & 1.027 & 0.751 & 0.420 & 0.411 & 0.009 & 0.131 & 0.000 & 0.001 & 0.000 & 0.000 & 0.025 & 0.496 \\
 & N = 10 & 0.290 & 0.294 & 0.320 & 0.423 & 1.119 & 0.750 & 0.313 & 0.266 & 0.271 & 0.000 & 0.271 & 0.000 & 0.271 & 0.000 & 0.271 & 0.000 \\
 & N = 30 & 0.291 & 0.321 & 0.317 & 0.420 & 1.126 & 0.750 & 0.315 & 0.266 & 0.266 & 0.000 & 0.266 & 0.000 & 0.266 & 0.000 & 0.266 & 0.000 \\
\midrule
\multirow{3}{*}{Phantom middle} & N = 1 & 0.482 & 0.366 & 0.579 & 0.400 & 1.011 & 0.733 & 0.327 & 0.335 & 0.025 & 0.257 & 0.043 & 0.496 & 0.000 & 0.001 & 0.036 & 0.485 \\
 & N = 10 & 0.321 & 0.353 & 0.319 & 0.388 & 1.070 & 0.733 & 0.284 & 0.276 & 0.263 & 0.000 & 0.263 & 0.000 & 0.263 & 0.000 & 0.263 & 0.000 \\
 & N = 30 & 0.319 & 0.358 & 0.317 & 0.387 & 1.078 & 0.733 & 0.282 & 0.277 & 0.264 & 0.000 & 0.264 & 0.000 & 0.264 & 0.000 & 0.264 & 0.000 \\
\midrule
\multirow{3}{*}{Phantom hard} & N = 1 & 0.323 & 0.229 & 0.449 & 0.265 & 0.339 & 0.248 & 0.333 & 0.238 & 0.061 & 0.291 & 0.017 & 0.063 & 0.079 & 0.159 & 0.176 & 0.301 \\
 & N = 10 & 0.275 & 0.226 & 0.245 & 0.248 & 0.321 & 0.246 & 0.248 & 0.181 & 0.233 & 0.000 & 0.233 & 0.000 & 0.233 & 0.000 & 0.233 & 0.000 \\
 & N = 30 & 0.275 & 0.225 & 0.247 & 0.243 & 0.325 & 0.246 & 0.249 & 0.182 & 0.237 & 0.000 & 0.237 & 0.000 & 0.237 & 0.000 & 0.237 & 0.000 \\
\midrule
\multirow{3}{*}{Chicken} & N = 1 & 0.810 & 0.529 & 0.496 & 0.383 & 0.908 & 0.558 & 0.566 & 0.453 & 0.049 & 0.626 & 0.013 & 0.161 & 0.700 & 1.223 & 0.036 & 0.493 \\
 & N = 10 & 0.537 & 0.463 & 0.429 & 0.373 & 0.609 & 0.557 & 0.382 & 0.346 & 0.251 & 0.000 & 0.251 & 0.000 & 0.522 & 1.181 & 0.251 & 0.000 \\
 & N = 30 & 0.540 & 0.481 & 0.430 & 0.371 & 0.608 & 0.557 & 0.389 & 0.359 & 0.253 & 0.000 & 0.253 & 0.000 & 0.511 & 1.180 & 0.253 & 0.000 \\
\midrule
\multirow{3}{*}{Porcine} & N = 1 & 0.433 & 0.372 & 0.427 & 0.337 & 0.800 & 0.666 & 0.196 & 0.367 & 0.047 & 0.401 & 0.030 & 0.226 & 0.001 & 0.002 & 0.038 & 0.467 \\
 & N = 10 & 0.300 & 0.396 & 0.330 & 0.330 & 0.696 & 0.664 & 0.256 & 0.280 & 0.243 & 0.000 & 0.243 & 0.000 & 0.243 & 0.000 & 0.243 & 0.000 \\
 & N = 30 & 0.298 & 0.397 & 0.332 & 0.333 & 0.696 & 0.664 & 0.252 & 0.282 & 0.242 & 0.000 & 0.242 & 0.000 & 0.242 & 0.000 & 0.244 & 0.108 \\
\bottomrule
\end{tabular}%
}
\tablenote{\textit{Note:} Fit: RMS nearest-neighbor distance between the predicted and the target surface at the $N\times N$ reference points. Surf.: point-to-point distance over all points of the pre-deformed surface (the same points for every $N$). Pal-: palpation-vector components optimized; Tissue-: palpation-center components optimized (Tissue-3DOF: $x$ and $y$). The other inputs are fixed at their true values and removed from the optimization. Targets: $x,y\in\{-2,0,2\}$~mm, $z\in\{-6,-4,-2\}$~mm. Start offset $(2,-2,-6)$~mm on the optimized components, $10\times10$ iterations. Known correspondence. The fit error has a sampling floor of 0.23--0.27~mm (Tissue- modes: true palpation vector, full-surface error 0.000~mm for $N\geq10$, except chicken Tissue-z, 1.18~mm, and porcine Tissue-3DOF at $N=30$, 0.11~mm).}
\end{table*}

\clearpage


\begin{thebibliography}{10}
\providecommand{\url}[1]{#1}
\csname url@rmstyle\endcsname
\providecommand{\newblock}{\relax}
\providecommand{\bibinfo}[2]{#2}
\providecommand\BIBentrySTDinterwordspacing{\spaceskip=0pt\relax}
\providecommand\BIBentryALTinterwordstretchfactor{4}
\providecommand\BIBentryALTinterwordspacing{\spaceskip=\fontdimen2\font plus
\BIBentryALTinterwordstretchfactor\fontdimen3\font minus
  \fontdimen4\font\relax}
\providecommand\BIBforeignlanguage[2]{{%
\expandafter\ifx\csname l@#1\endcsname\relax
\typeout{** WARNING: IEEEtran.bst: No hyphenation pattern has been}%
\typeout{** loaded for the language `#1'. Using the pattern for}%
\typeout{** the default language instead.}%
\else
\language=\csname l@#1\endcsname
\fi
#2}}

\bibitem{pannek2024exploring}
S.~Pannek, S.~Dehghani, M.~Sommersperger, P.~Zhang, P.~Gehlbach, M.~A. Nasseri,
  I.~Iordachita, and N.~Navab, ``Exploring the needle tip interaction force
  with retinal tissue deformation in vitreoretinal surgery,'' in \emph{2024
  IEEE International Conference on Robotics and Automation (ICRA)}.\hskip 1em
  plus 0.5em minus 0.4em\relax IEEE, 2024, pp. 16\,999--17\,005.

\bibitem{gupta1999surgical} P.~K. Gupta, P.~S. Jensen, and E.~de~Juan~Jr, ``Surgical forces and tactile perception during retinal microsurgery,'' in \emph{International Conference on Medical Image Computing and Computer-Assisted Intervention}.\hskip 1em plus 0.5em minus 0.4em\relax Springer, 1999, pp. 1218--1225.

\bibitem{liang2026vivo}
Z.~Liang, N.~Thareja, P.~Zhang, C.~Joyce, S.~Atar, F.~Richter, G.~Jacobsen,
  S.~Liu, R.~Broderick, and M.~Yip, ``In vivo feasibility study of humanoid
  robots in surgery,'' \emph{Nature}, pp. 1--9, 2026.

\bibitem{yip2019robot}
M.~Yip and N.~Das, ``Robot autonomy for surgery,'' in \emph{The Encyclopedia of
  MEDICAL ROBOTICS: Volume 1 Minimally Invasive Surgical Robotics}.\hskip 1em
  plus 0.5em minus 0.4em\relax World Scientific, 2019, pp. 281--313.

\bibitem{nguyen2020systematic}
T.-N. Nguyen, M.-C. Ho~Ba~Tho, and T.-T. Dao, ``A systematic review of
  real-time medical simulations with soft-tissue deformation: Computational
  approaches, interaction devices, system architectures, and clinical
  validations,'' \emph{Applied Bionics and Biomechanics}, vol. 2020, no.~1, p.
  5039329, 2020.

\bibitem{nowakowski2024learning}
L.~Nowakowski and R.~V. Patel, ``Learning based estimation of tool-tissue
  interaction forces for stationary and moving environments,'' \emph{IEEE
  Robotics and Automation Letters}, vol.~9, no.~12, pp. 11\,266--11\,273, 2024.

\bibitem{wang2025dual}
J.~Wang, Z.~Zhou, Y.~Cui, J.~Cui, L.~Qin, T.~Xu, Z.~Yi, and X.~Wu, ``Dual
  autoencoder-based joint learning: Enhancing depth classification of hard
  inclusions in soft tissue for robotic palpation,'' \emph{IEEE/ASME
  Transactions on Mechatronics}, 2025.

\bibitem{misra2008modeling}
S.~Misra, K.~Ramesh, and A.~M. Okamura, ``Modeling of tool-tissue interactions
  for computer-based surgical simulation: A literature review,''
  \emph{Presence}, vol.~17, no.~5, pp. 463--491, 2008.

\bibitem{ahn2010measurement} B.~Ahn and J.~Kim, ``Measurement and characterization of soft tissue behavior with surface deformation and force response under large deformations,'' \emph{Medical Image Analysis}, vol.~14, no.~2, pp. 138--148, 2010.

\bibitem{zhang2017deformable} J.~Zhang, Y.~Zhong, and C.~Gu, ``Deformable models for surgical simulation: a survey,'' \emph{IEEE Reviews in Biomedical Engineering}, vol.~11, pp. 143--164, 2018.

\bibitem{mir2024minimally}
M.~Mir, J.~Chen, A.~Patel, M.~R. Pinezich, B.~A. Guenthart,
  G.~Vunjak-Novakovic, and J.~Kim, ``A minimally invasive robotic tissue
  palpation device,'' \emph{IEEE Transactions on Biomedical Engineering},
  vol.~71, no.~6, pp. 1958--1968, 2024.

\bibitem{bhattacharjee2024modeling}
A.~Bhattacharjee, M.~T. Loghmani, and S.~Anwar, ``Modeling and simulation of
  robotic palpation to detect subsurface soft tissue anomaly for presurgical
  assessment,'' \emph{Journal of Engineering and Science in Medical Diagnostics
  and Therapy}, vol.~7, no.~3, p. 031002, 2024.

\bibitem{uppuluri2024seebelow} R.~Uppuluri, A.~Bhattacharjee, S.~Anwar, and Y.~She, ``{SeeBelow}: Sub-dermal {3D} reconstruction of tumors with surgical robotic palpation and tactile exploration,'' in \emph{2024 IEEE/RSJ International Conference on Intelligent Robots and Systems (IROS)}.\hskip 1em plus 0.5em minus 0.4em\relax IEEE, 2024, pp. 6961--6968.

\bibitem{lee2025image}
Y.-j. Lee, S.-w. Bang, J.-b. Hong, and S.~Park, ``Image-free tumor segmentation
  of soft tissue using a minimally invasive robotic palpation system,''
  \emph{IEEE Transactions on Biomedical Engineering}, 2025.

\bibitem{hong2025intraoperative} J.~Hong, Y.~Lee, Y.~Ryu, H.~Lee, J.~Park, and S.~Park, ``Intraoperative tumor localization using sweeping palpation in robot-assisted minimally invasive surgery ({RMIS}),'' \emph{IEEE Robotics and Automation Letters}, 2025.

\bibitem{ju2022autonomous}
F.~Ju, H.~Ye, D.~Bai, Y.~Zhang, C.~Zhu, Y.~Cao, and W.~Yue, ``Autonomous tumor
  palpation and resection path planning using tactile array sensor and deep
  reinforcement learning for surgical robot,'' in \emph{2022 IEEE International
  Conference on Robotics and Biomimetics (ROBIO)}.\hskip 1em plus 0.5em minus
  0.4em\relax IEEE, 2022, pp. 871--876.

\bibitem{blostein1987error} S.~D. Blostein and T.~S. Huang, ``Error analysis in stereo determination of 3-D point positions,'' \emph{IEEE Transactions on Pattern Analysis and Machine Intelligence}, vol.~PAMI-9, no.~6, pp. 752--765, 1987.

\bibitem{stoyanov2010real}
D.~Stoyanov, M.~V. Scarzanella, P.~Pratt, and G.-Z. Yang, ``Real-time stereo
  reconstruction in robotically assisted minimally invasive surgery,'' in
  \emph{International Conference on Medical Image Computing and
  Computer-Assisted Intervention}.\hskip 1em plus 0.5em minus 0.4em\relax
  Springer, 2010, pp. 275--282.

\bibitem{huang1991optical} D.~Huang, E.~A. Swanson, C.~P. Lin, J.~S. Schuman, W.~G. Stinson, W.~Chang, M.~R. Hee, T.~Flotte, K.~Gregory, C.~A. Puliafito, \emph{et~al.}, ``Optical coherence tomography,'' \emph{Science}, vol. 254, no. 5035, pp. 1178--1181, 1991.

\bibitem{drexler2008optical}
W.~Drexler and J.~G. Fujimoto, \emph{Optical coherence tomography: technology
  and applications}.\hskip 1em plus 0.5em minus 0.4em\relax Springer Science \&
  Business Media, 2008.

\bibitem{carrasco2017review} O.~M. Carrasco-Zevallos, C.~Viehland, B.~Keller, M.~Draelos, A.~N. Kuo, C.~A. Toth, and J.~A. Izatt, ``Review of intraoperative optical coherence tomography: technology and applications,'' \emph{Biomedical Optics Express}, vol.~8, no.~3, pp. 1607--1637, 2017.

\bibitem{kim2023towards} J.~W. Kim, S.~Wei, P.~Zhang, P.~Gehlbach, J.~U. Kang, I.~Iordachita, and M.~Kobilarov, ``Towards deep learning guided autonomous eye surgery using microscope and {iOCT} images,'' \emph{arXiv preprint arXiv:2306.10127}, 2023.

\bibitem{draelos2019optical} M.~Draelos, G.~Tang, B.~Keller, A.~Kuo, K.~Hauser, and J.~A. Izatt, ``Optical coherence tomography guided robotic needle insertion for deep anterior lamellar keratoplasty,'' \emph{IEEE Transactions on Biomedical Engineering}, vol.~67, no.~7, pp. 2073--2083, 2020.

\bibitem{muandet2013domain} K.~Muandet, D.~Balduzzi, and B.~Sch{\"o}lkopf, ``Domain generalization via invariant feature representation,'' in \emph{International Conference on Machine Learning}.\hskip 1em plus 0.5em minus 0.4em\relax PMLR, 2013, pp. 10--18.

\bibitem{xu2021learning} M.~Xu, M.~Islam, C.~M. Lim, and H.~Ren, ``Learning domain adaptation with model calibration for surgical report generation in robotic surgery,'' in \emph{2021 IEEE International Conference on Robotics and Automation (ICRA)}.\hskip 1em plus 0.5em minus 0.4em\relax IEEE, 2021, pp. 12\,350--12\,356.

\bibitem{yip2023artificial}
M.~Yip, S.~Salcudean, K.~Goldberg, K.~Althoefer, A.~Menciassi, J.~D. Opfermann,
  A.~Krieger, K.~Swaminathan, C.~J. Walsh, H.~Huang, \emph{et~al.},
  ``Artificial intelligence meets medical robotics,'' \emph{Science}, vol. 381,
  no. 6654, pp. 141--146, 2023.

\bibitem{neidhardt2023optical} M.~Neidhardt, R.~Mieling, M.~Bengs, and A.~Schlaefer, ``Optical force estimation for interactions between tool and soft tissues,'' \emph{Scientific Reports}, vol.~13, no.~1, p. 506, 2023.

\bibitem{chen2024surgem} J.~Chen, E.~Kobayashi, I.~Sakuma, and N.~Tomii, ``Surgem: A vision-based surgery environment modeling framework for constructing a digital twin toward autonomous soft tissue manipulation,'' \emph{IEEE Robotics and Automation Letters}, vol.~9, no.~11, pp. 9789--9796, 2024.

\bibitem{nichols2015methods}
K.~A. Nichols and A.~M. Okamura, ``Methods to segment hard inclusions in soft
  tissue during autonomous robotic palpation,'' \emph{IEEE Transactions on
  Robotics}, vol.~31, no.~2, pp. 344--354, 2015.

\bibitem{pinzon2016prevailing} D.~Pinzon, S.~Byrns, and B.~Zheng, ``Prevailing trends in haptic feedback simulation for minimally invasive surgery,'' \emph{Surgical Innovation}, vol.~23, no.~4, pp. 415--421, 2016.

\bibitem{okamura2009haptic} A.~M. Okamura, ``Haptic feedback in robot-assisted minimally invasive surgery,'' \emph{Current Opinion in Urology}, vol.~19, no.~1, pp. 102--107, 2009.

\bibitem{konstantinova2014implementation}
J.~Konstantinova, A.~Jiang, K.~Althoefer, P.~Dasgupta, and T.~Nanayakkara,
  ``Implementation of tactile sensing for palpation in robot-assisted minimally
  invasive surgery: A review,'' \emph{IEEE Sensors Journal}, vol.~14, no.~8,
  pp. 2490--2501, 2014.

\bibitem{taylor2016medical} R.~H. Taylor, A.~Menciassi, G.~Fichtinger, P.~Fiorini, and P.~Dario, ``Medical robotics and computer-integrated surgery,'' in \emph{Springer Handbook of Robotics}.\hskip 1em plus 0.5em minus 0.4em\relax Springer, 2016, pp. 1657--1684.

\bibitem{ma2025robotics}
G.~Ma, M.~McCloud, Y.~Tian, A.~Narawane, H.~Shi, R.~Trout, R.~P. McNabb, A.~N.
  Kuo, and M.~Draelos, ``Robotics and optical coherence tomography: current
  works and future perspectives,'' \emph{Biomedical Optics Express}, vol.~16,
  no.~2, pp. 578--602, 2025.

\bibitem{liu2025data} H.~Liu, Y.~Han, D.~Emerson, Y.~Rabin, and L.~B. Kara, ``A data-driven approach for real-time soft tissue deformation prediction using nonlinear presurgical simulations,'' \emph{PLoS ONE}, vol.~20, no.~4, p. e0319196, 2025.

\bibitem{liang2024real} X.~Liang, F.~Liu, Y.~Zhang, Y.~Li, S.~Lin, and M.~Yip, ``Real-to-sim deformable object manipulation: Optimizing physics models with residual mappings for robotic surgery,'' in \emph{2024 IEEE International Conference on Robotics and Automation (ICRA)}.\hskip 1em plus 0.5em minus 0.4em\relax IEEE, 2024, pp. 15\,471--15\,477.

\bibitem{liu2021real}
F.~Liu, Z.~Li, Y.~Han, J.~Lu, F.~Richter, and M.~C. Yip, ``Real-to-sim
  registration of deformable soft tissue with position-based dynamics for
  surgical robot autonomy,'' in \emph{2021 IEEE International Conference on
  Robotics and Automation (ICRA)}.\hskip 1em plus 0.5em minus 0.4em\relax IEEE,
  2021, pp. 12\,328--12\,334.

\bibitem{camara2016soft} M.~Camara, E.~Mayer, A.~Darzi, and P.~Pratt, ``Soft tissue deformation for surgical simulation: a position-based dynamics approach,'' \emph{International Journal of Computer Assisted Radiology and Surgery}, vol.~11, no.~6, pp. 919--928, 2016.

\bibitem{pan2015real}
J.~Pan, J.~Bai, X.~Zhao, A.~Hao, and H.~Qin, ``Real-time haptic manipulation
  and cutting of hybrid soft tissue models by extended position-based
  dynamics,'' \emph{Computer Animation and Virtual Worlds}, vol.~26, no. 3-4,
  pp. 321--335, 2015.

\bibitem{guo2025real}
Y.~Guo, D.~Kou, X.~Zhang, L.~Zhang, and K.~Cao, ``A real-time virtual liver
  simulator using position based dynamics with compliant constraints for
  medical applications,'' \emph{Scientific Reports}, vol.~15, no.~1, p. 26557,
  2025.

\bibitem{fang2023state}
J.~Fang, L.~You, E.~Chaudhry, and J.~Zhang, ``State-of-the-art improvements and
  applications of position based dynamics,'' \emph{Computer Animation and
  Virtual Worlds}, vol.~34, no.~5, p. e2143, 2023.

\bibitem{zhai2025fast} Z.~Zhai, E.~Wang, and X.~Chen, ``Fast geometric deep learning for intraoperative soft tissue deformation estimation: Towards real-time {AR} guidance in liver surgery,'' \emph{Medical Engineering \& Physics}, p. 104409, 2025.

\bibitem{tonutti2017machine} M.~Tonutti, G.~Gras, and G.-Z. Yang, ``A machine learning approach for real-time modelling of tissue deformation in image-guided neurosurgery,'' \emph{Artificial Intelligence in Medicine}, vol.~80, pp. 39--47, 2017.

\bibitem{kim2017data}
M.~Kim, G.~Pons-Moll, S.~Pujades, S.~Bang, J.~Kim, M.~J. Black, and S.-H. Lee,
  ``Data-driven physics for human soft tissue animation,'' \emph{ACM
  Transactions on Graphics (TOG)}, vol.~36, no.~4, pp. 1--12, 2017.

\bibitem{huff2024deep}
R.~D. Huff, F.~Houghton, C.~C. Earl, E.~Ghajar-Rahimi, I.~Dogra, D.~Yu,
  C.~Harris-Adamson, C.~J. Goergen, and G.~D. O’Connell, ``Deep learning
  enables accurate soft tissue tendon deformation estimation in vivo via
  ultrasound imaging,'' \emph{Scientific Reports}, vol.~14, no.~1, p. 18401,
  2024.

\bibitem{gessert2020deep} N.~Gessert, M.~Bengs, M.~Schl{\"u}ter, and A.~Schlaefer, ``Deep learning with {4D} spatio-temporal data representations for {OCT}-based force estimation,'' \emph{Medical Image Analysis}, vol.~64, p. 101730, 2020.

\bibitem{sanchez2020learning}
A.~Sanchez-Gonzalez, J.~Godwin, T.~Pfaff, R.~Ying, J.~Leskovec, and
  P.~Battaglia, ``Learning to simulate complex physics with graph networks,''
  in \emph{Proc. Int. Conf. Mach. Learn. (ICML)}, 2020, pp. 8459--8468.

\bibitem{pfaff2021learning}
T.~Pfaff, M.~Fortunato, A.~Sanchez-Gonzalez, and P.~Battaglia, ``Learning
  mesh-based simulation with graph networks,'' in \emph{Proc. Int. Conf. Learn.
  Represent. (ICLR)}, 2021.

\bibitem{lampen2025learning}
N.~Lampen, D.~Kim, X.~Xu, X.~Fang, J.~Lee, T.~Kuang, H.~H. Deng, M.~A.
  Liebschner, J.~Gateno, and P.~Yan, ``Learning soft tissue deformation from
  incremental simulations,'' \emph{Medical Physics}, vol.~52, no.~3, pp.
  1914--1925, 2025.

\bibitem{ou2023sim}
Y.~Ou and M.~Tavakoli, ``Sim-to-real surgical robot learning and autonomous
  planning for internal tissue points manipulation using reinforcement
  learning,'' \emph{IEEE Robotics and Automation Letters}, vol.~8, no.~5, pp.
  2502--2509, 2023.

\bibitem{bracamonte2022patient}
J.~H. Bracamonte, S.~K. Saunders, J.~S. Wilson, U.~T. Truong, and J.~S. Soares,
  ``Patient-specific inverse modeling of in vivo cardiovascular mechanics with
  medical image-derived kinematics as input data: concepts, methods, and
  applications,'' \emph{Applied Sciences}, vol.~12, no.~8, p. 3954, 2022.

\bibitem{tsai1989new} R.~Y. Tsai and R.~K. Lenz, ``A new technique for fully autonomous and efficient {3D} robotics hand/eye calibration,'' \emph{IEEE Transactions on Robotics and Automation}, vol.~5, no.~3, pp. 345--358, 1989.

\bibitem{wojtkowski2002full}
M.~Wojtkowski, A.~Kowalczyk, R.~Leitgeb, and A.~F. Fercher, ``Full range
  complex spectral optical coherence tomography technique in eye imaging,''
  \emph{Optics Letters}, vol.~27, no.~16, pp. 1415--1417, 2002.

\bibitem{yap2013quantitative} F.~Y. Yap, J.~T. Bui, M.~G. Knuttinen, N.~M. Walzer, S.~J. Cotler, C.~A. Owens, J.~L. Berkes, and R.~C. Gaba, ``Quantitative morphometric analysis of hepatocellular carcinoma: development of a programmed algorithm and preliminary application,'' \emph{Diagnostic and Interventional Radiology}, vol.~19, no.~2, p.~97, 2013.

\bibitem{li2024graph}
D.~Li, C.~Lu, Z.~Chen, J.~Guan, J.~Zhao, and J.~Du, ``Graph neural networks in
  point clouds: A survey,'' \emph{Remote Sensing}, vol.~16, no.~14, p. 2518,
  2024.

\bibitem{qi2017pointnet} C.~R. Qi, H.~Su, K.~Mo, and L.~J. Guibas, ``{PointNet}: Deep learning on point sets for {3D} classification and segmentation,'' in \emph{Proceedings of the IEEE Conference on Computer Vision and Pattern Recognition}, 2017, pp. 652--660.

\bibitem{shi2020point} W.~Shi and R.~Rajkumar, ``{Point-GNN}: Graph neural network for {3D} object detection in a point cloud,'' in \emph{Proceedings of the IEEE/CVF Conference on Computer Vision and Pattern Recognition}, 2020, pp. 1711--1719.

\bibitem{sneddon1965relation}
I.~N. Sneddon, ``The relation between load and penetration in the axisymmetric
  {B}oussinesq problem for a punch of arbitrary profile,'' \emph{International
  Journal of Engineering Science}, vol.~3, no.~1, pp. 47--57, 1965.

\end{thebibliography}
\end{document}